%% file: main.tex
\documentclass[a4paper,fleqn]{cas-sc}

\usepackage{graphicx}
\usepackage{xurl}
\usepackage{caption}
\usepackage{subcaption}
\usepackage{float}
\usepackage{afterpage}
\usepackage{placeins}
\usepackage{amsmath}
\usepackage{amssymb}
\usepackage{amsfonts}
\usepackage{amsthm}
\usepackage{bm}
\usepackage{multirow}
\usepackage{algorithm}
\usepackage{algorithmic}
\usepackage{booktabs}
\usepackage{threeparttable}
\usepackage{array}
\usepackage{tikz}
\usetikzlibrary{arrows.meta,positioning,calc,fit,backgrounds}
\usepackage[numbers,square,sort&compress]{natbib}
\ExplSyntaxOn
\RenewDocumentCommand \emailauthor { m m }
  { \int_gincr:N \g_ead_int
    \seq_gput_right:Nn \g_stm_ead_seq
      { { \ttfamily \fontsize{7}{8.4}\selectfont \tl_to_str:n { #1 } } \parsename { #2 } \space (\eadauthor) } }
\ExplSyntaxOff
\newcommand{\PRstatement}[1]{\par\smallskip\noindent\textbf{#1.}\enspace\ignorespaces}

\input{math_commands}

\RenewDocumentCommand{\printorcid}{}{}

\makeatletter
\newenvironment{plainfigure}[1][t]{\@float{figure}[#1]}{\end@float}
\makeatother

\begin{document}

\shorttitle{Multiscale Label Manifolds for Label Distribution Learning}
\shortauthors{Chuyi Dai et~al.}

\title[mode=title]{Multiscale Label Manifolds for Label Distribution Learning}

\author[1]{Chuyi Dai}
\ead{cdai4@ualberta.ca}

\author[1,2,3,4]{Suping Xu}
\cormark[1]
\ead{suping2@ualberta.ca}

\author[5]{Minglei Yuan}
\ead{mlyuan@aufe.edu.cn}

\author[6]{Ding Liu}
\ead{dliu@xidian.edu.cn}

\affiliation[1]{organization={Department of Electrical and Computer Engineering, University of Alberta},
                addressline={Edmonton, AB~T6G~2R3},
                country={Canada}}

\affiliation[2]{organization={School of Management, Nanjing University of Posts and Telecommunications},
                addressline={Nanjing~210003},
                country={China}}

\affiliation[3]{organization={State Key Laboratory of Novel Software Technology, Nanjing University},
                addressline={Nanjing~210023},
                country={China}}

\affiliation[4]{organization={Key Laboratory of Symbolic Computation and Knowledge Engineering of Ministry of Education, Jilin University},
                addressline={Changchun~130012},
                country={China}}

\affiliation[5]{organization={School of Computer and Information Engineering, Anhui University of Finance and Economics},
                addressline={Bengbu~233030},
                country={China}}

\affiliation[6]{organization={School of Mechano-Electronic Engineering, Xidian University},
                addressline={Xi'an~710071},
                country={China}}

\cortext[cor1]{Corresponding author}

\begin{abstract}
Label correlations are widely exploited in label distribution learning
(LDL), yet the relationship between two labels can shift or even invert
between broad sample groups and finer subgroups. Standard label manifolds
fitted to raw label distributions cannot separate these patterns because
larger between-group variations dominate within-group deviations. We
propose \textbf{C}oarse-to-\textbf{F}ine \textbf{M}ultiscale
\textbf{L}abel \textbf{D}istribution \textbf{M}anifolds (CFM-LDM). Using
a granular-ball hierarchy, CFM-LDM decomposes observed label distributions
into orthogonal scale components, from coarse group means to progressively
finer deviations, and estimates a distinct label manifold at each scale.
Applying these manifolds directly to nested group-mean or full predictions
introduces cross-scale overlap. Because each finer group mean still
contains all coarser components, finer-scale manifolds impose redundant
penalties on those components even under opposing label relationships.
CFM-LDM eliminates this overlap through scale-matched manifold
regularization, decomposing the predictions along the same hierarchy so
that each manifold regularizes only the prediction component at its own
scale. Under nested cross-validation on 16 benchmark datasets, CFM-LDM
achieves the best mean rank among 11 methods across all six evaluation
metrics. Ablation studies confirm consistent improvements from both
scale-specific manifolds and scale matching, most notably on benchmarks
with deeper granular hierarchies.
\end{abstract}

\begin{keywords}
Label distribution learning \sep Label correlations \sep Label manifold \sep Multiscale learning \sep Granular-ball computing
\end{keywords}

\maketitle
\hypersetup{pdfauthor={Chuyi Dai, Suping Xu, Minglei Yuan, Ding Liu}, pdfsubject={},
  pdfkeywords={Label distribution learning, Label correlations, Label manifold, Multiscale learning, Granular-ball computing}}

\input{sections/1_introduction}
\input{sections/2_related_work}
\input{sections/3_preliminaries}
\input{sections/4_method}
\input{sections/5_experiments}
\input{sections/6_conclusion}

\PRstatement{Declaration of generative AI and AI-assisted technologies}
During the preparation of this work the authors used ChatGPT (OpenAI) in
order to improve the language of the manuscript, and gpt-image-2.6 (OpenAI) to
generate the four face images in Figure~\ref{fig:motivation}(a), which are
shown for illustration only.
After using these tools, the authors reviewed and edited the content as
needed and take full responsibility for the content of this paper.

\bibliographystyle{elsarticle-num-names}
\bibliography{references}

\end{document}

%% file: math_commands.tex
\newcommand{\R}{\mathbb{R}}

\newcommand{\ones}{\mathbf{1}}
\newcommand{\Dhat}{\widehat{D}}

\newcommand{\dhat}{\hat{d}}

\newcommand{\CE}{\mathrm{CE}}

\newcommand{\Proj}{\Pi}
\newcommand{\Fnorm}[1]{\left\lVert #1 \right\rVert_F}
\newcommand{\Tr}{\mathrm{tr}}
\DeclareMathOperator*{\argmin}{arg\,min}
\DeclareMathOperator*{\argmax}{arg\,max}
\DeclareMathOperator{\diag}{diag}
\DeclareMathOperator{\rank}{rank}

\newcommand{\method}{\mbox{CFM-LDM}}

%% file: sections/1_introduction.tex
\section{Introduction}
\label{sec:introduction}

In many real-world tasks, an instance can be described by multiple labels,
but these labels may describe the instance to different degrees.
Single-label learning assigns just one label per instance; multi-label
learning identifies all relevant labels yet leaves their relative
importance unspecified \citep{zhang2014review,shao2018multi}. Label distribution learning (LDL)
\citep{geng2016} addresses this limitation by representing each instance with
a normalized vector of nonnegative label description degrees, where each
degree indicates how strongly the corresponding label describes the instance
and all degrees sum to one. For example, a person opening an unexpected gift
may be described as both happy and surprised, with description degrees of 0.7
and 0.3, respectively. LDL has found applications in facial age
estimation \citep{agefaces}, emotion recognition \citep{emotion,rafml}, facial
beauty assessment \citep{beautyldl2017}, and visual sentiment analysis
\citep{visualsentiment2017}.

Many LDL methods improve prediction accuracy by exploiting label
correlations \citep{ldllc,ldlsf,mlcldl2024,gldl2024}. These methods learn how
the description degrees of different labels vary together across instances.
However, the relationship between two labels may be strong for some instances
and weak for others. Such differences motivate the distinction between
global and local label correlations \citep{ldllclr2019}. Existing methods
model these correlations in various ways, such as low-rank constraints
\citep{edllrl} or label manifolds \citep{ldlldm}. In particular, a label
manifold learns correlations directly from the data by reconstructing each
label's description degree from those of the other labels.
A global manifold fits one shared set of weights to all instances. Local
manifolds relax this assumption, letting the weights adapt across groups
of similar instances \citep{ldlpldm2025,ldlfc}.

However, both global and local manifolds focus on which instances share the
same relationships. They do not separate how labels vary across groups from
how they vary within each group. In fact, these two patterns can move in
opposite directions. For example, suppose four facial expression images are
divided into a sad group and a cheerful group, as shown in
Figure~\ref{fig:motivation}(a). Between the two groups, the mean description
degrees of happiness and surprise both rise from $0.20$ to $0.40$. Within
each group, however, the happier face shows less surprise. The global
manifold in Figure~\ref{fig:motivation}(b) fits all four faces with one set
of weights, so the larger between-group shift overshadows the within-group trend.
A local manifold learned from the cheerful faces alone avoids mixing the two
groups. Even so, the original distributions in that group are dominated by
their group mean rather than the small deviations around it, so the local
manifold still misses the opposite within-group trend. Subtracting each
group's mean distribution from its members separates the two patterns,
allowing one manifold to be learned from the group means and another from the
within-group deviations. As shown in Figure~\ref{fig:motivation}(c), these
two manifolds capture the positive between-group trend and the negative
within-group trend separately. This example uses only one level of groups, but
each group can be divided further into finer subgroups, forming a
coarse-to-fine hierarchy as in granular computing
\citep{yao2013granular,gbc2019}.
Repeating this separation across nested levels lets us estimate a distinct
manifold at each scale, capturing \emph{multiscale label correlations}.

\begin{plainfigure}[htbp]
    \centering
    \begin{subfigure}[t]{\textwidth}
        \centering
        \includegraphics[width=\linewidth]{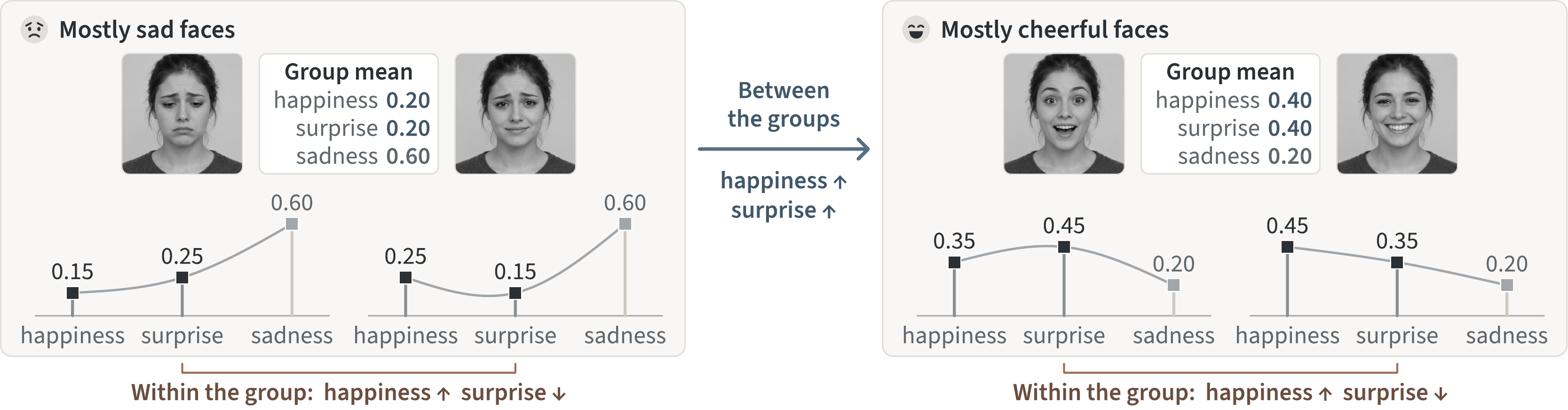}
        \caption{}
        \label{fig:motivation-faces}
    \end{subfigure}

    \vspace{4pt}
    \begin{subfigure}[t]{0.49\textwidth}
        \centering
        \includegraphics[width=\linewidth]{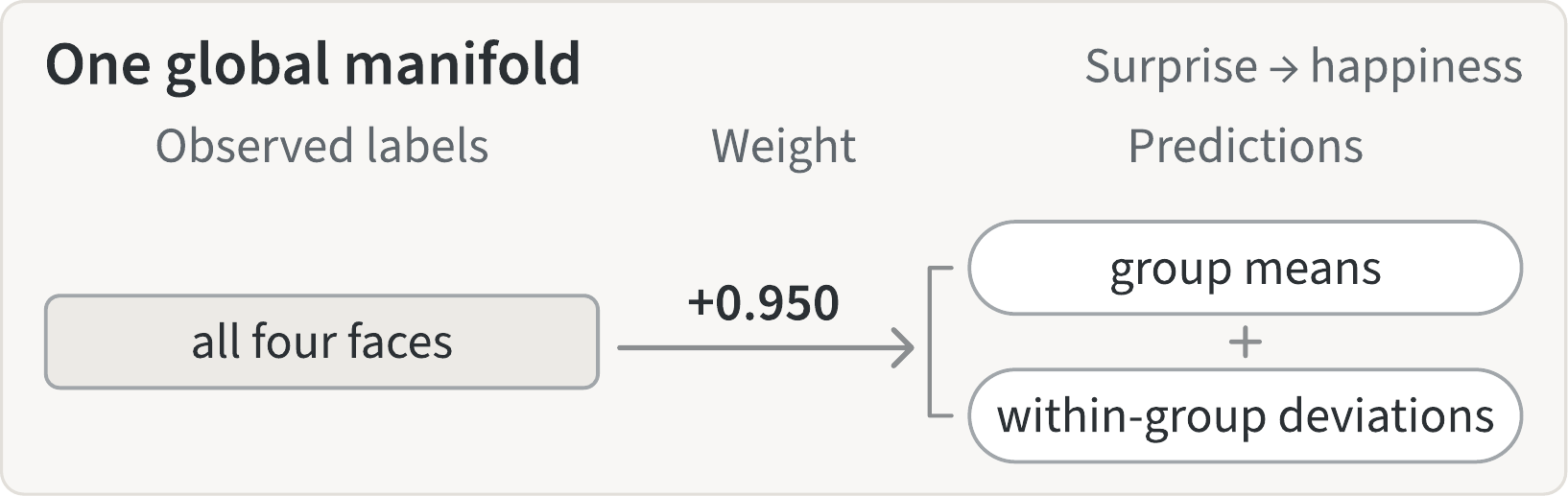}
        \caption{}
        \label{fig:motivation-existing}
    \end{subfigure}\hspace{0.019\textwidth}%
    \begin{subfigure}[t]{0.49\textwidth}
        \centering
        \includegraphics[width=\linewidth]{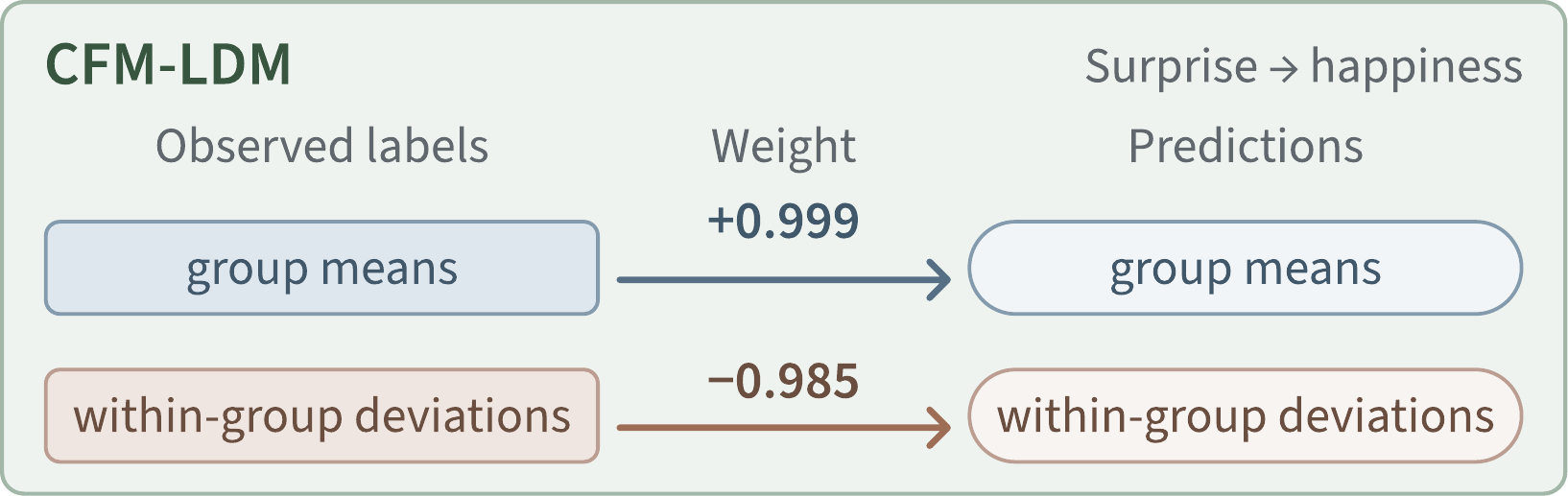}
        \caption{}
        \label{fig:motivation-cfmldm}
    \end{subfigure}
    \caption{A two-scale example where label correlations reverse across
    scales. (a) Happiness and surprise rise together between the two groups,
    but move in opposite directions within each group. (b) One global manifold
    fits all four faces with a single weight. (c) \method{} learns separate
    manifolds from the group means and within-group deviations to guide the
    corresponding components of the predictions. The numbers show the weight of surprise
    in reconstructing happiness. The four faces in (a) were generated with
    gpt-image-2.6 (OpenAI) for illustration only.}
    \label{fig:motivation}
\end{plainfigure}

Learning label manifolds across scales still leaves open which part of the
predictions each manifold should regularize. A straightforward approach
applies each manifold directly to the group-mean predictions at its scale,
and applies the finest manifold to the individual predictions. However,
each finer group sits inside a coarser one, so its group-mean prediction
still carries the coarser group means. Every finer manifold therefore
imposes an extra penalty on those coarse group means, as illustrated in
Figure~\ref{fig:scale-matching}(a). For example, consider the faces in
Figure~\ref{fig:motivation}(a), and suppose the predictions for both
cheerful faces shift equally from happiness toward surprise while the sad
faces stay fixed. This change affects only the cheerful group mean, leaving
each face's deviation from that mean unchanged. The coarse manifold already
governs this group-mean shift. Applying the fine manifold to the full
predictions imposes a conflicting second penalty on that same shift,
despite having been fitted to the opposite within-group relationship.

\begin{plainfigure}[t]
\centering
\begin{subfigure}[t]{0.49\textwidth}
    \centering
    \includegraphics[width=\linewidth]{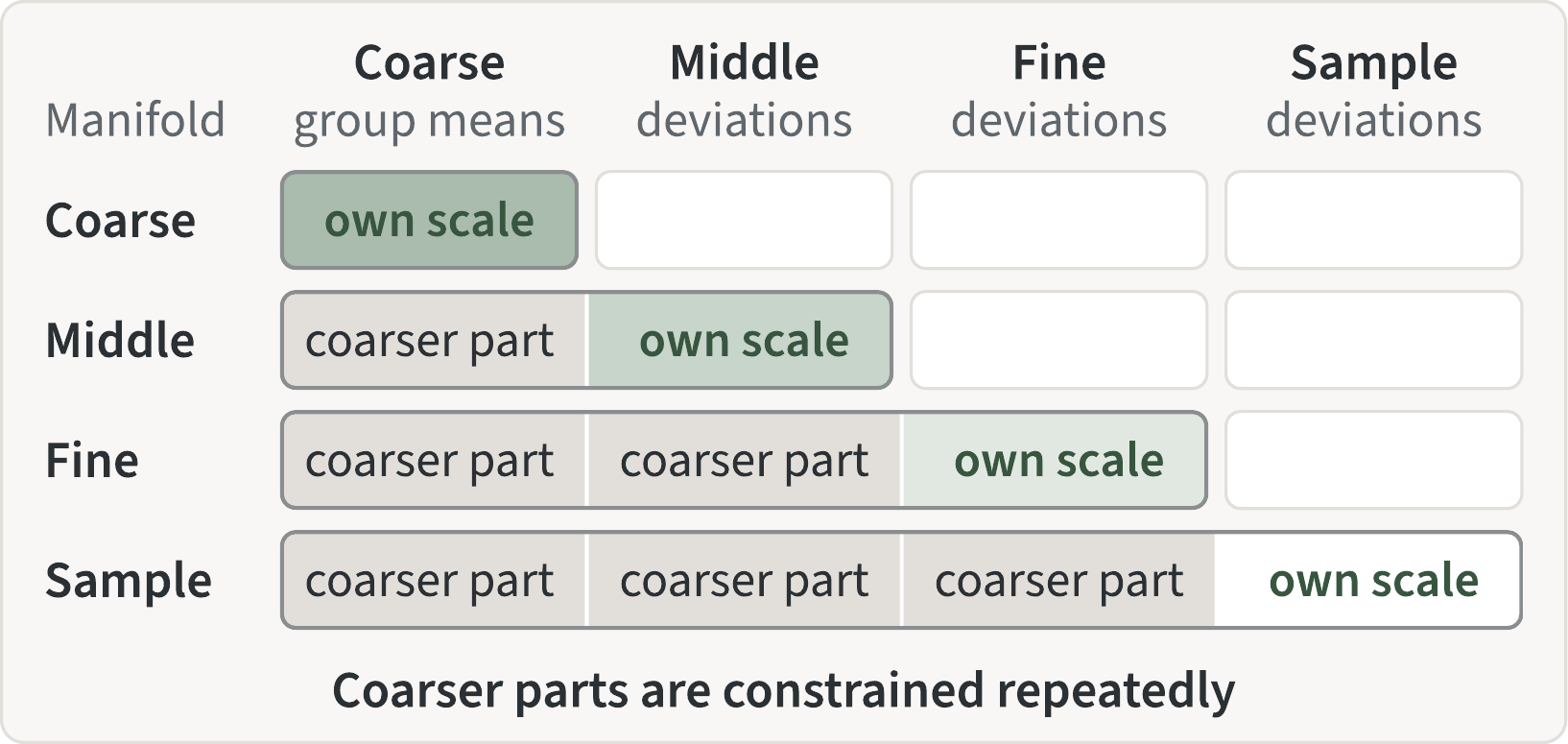}
    \caption{}
\end{subfigure}\hspace{0.019\textwidth}%
\begin{subfigure}[t]{0.49\textwidth}
    \centering
    \includegraphics[width=\linewidth]{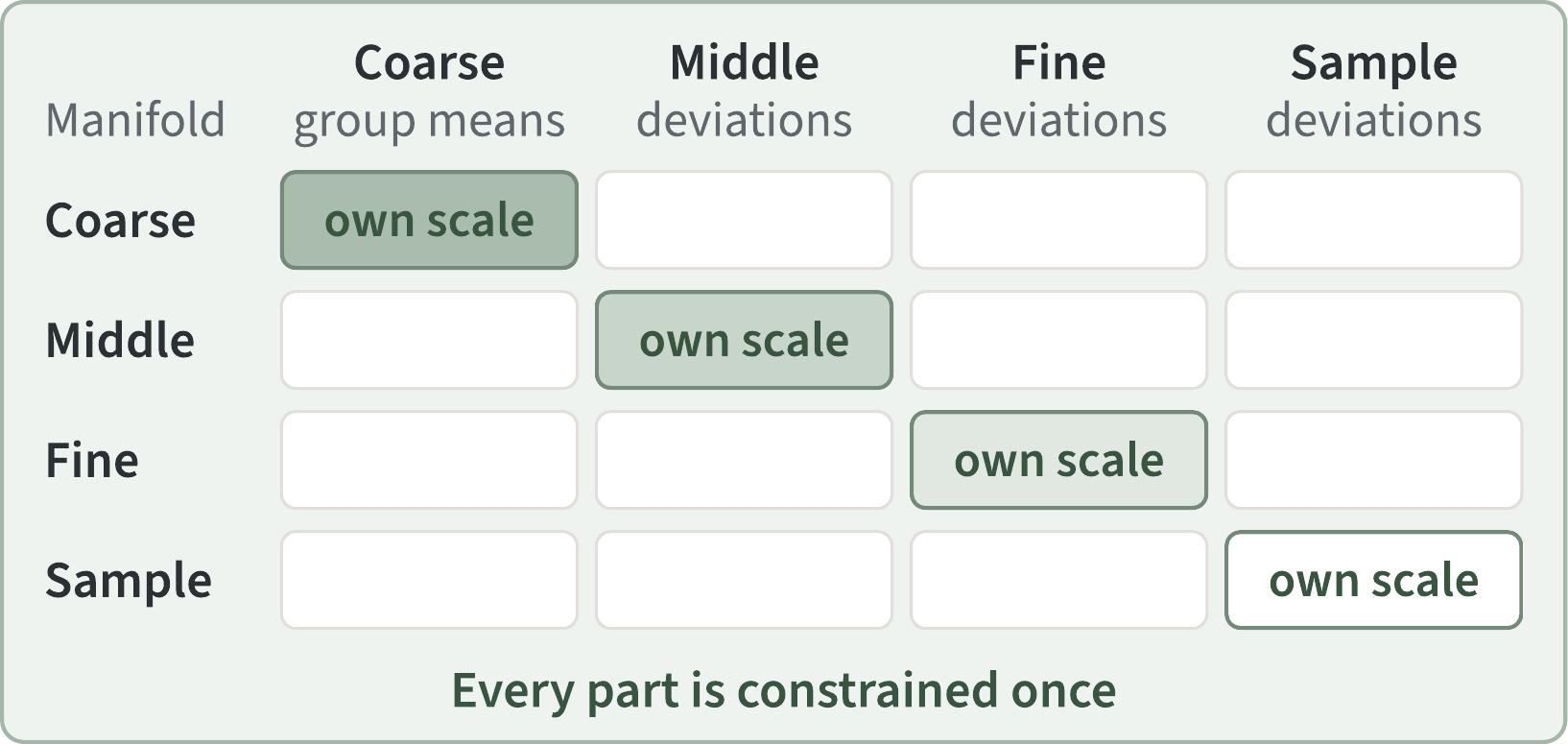}
    \caption{}
\end{subfigure}
\caption{Predicted scale components regularized by each manifold. (a)
Applying each manifold directly to nested group-mean predictions exposes
coarse components to redundant penalties from finer manifolds. (b)
Scale-matched manifold regularization in \method{} pairs each manifold
exclusively with its own scale component, so each component is regularized
once.}
\label{fig:scale-matching}
\end{plainfigure}

We therefore propose \textbf{C}oarse-to-\textbf{F}ine
\textbf{M}ultiscale \textbf{L}abel \textbf{D}istribution \textbf{M}anifolds
(\method{}). The method builds a coarse-to-fine hierarchy of nested groups
by adaptively partitioning similar samples into granular balls, then
decomposes both the observed label distributions and the model predictions
along this hierarchy into scale components, ranging from coarse group means
down to individual deviations. A separate label manifold is learned from
each observed component and applied solely to the corresponding prediction
component, a design we call \emph{scale-matched manifold regularization}.
As Figure~\ref{fig:scale-matching}(b) shows, each scale component is
regularized once by its matched manifold. Our main contributions are
threefold:
\begin{itemize}
\item We introduce multiscale label manifolds to model label dependencies
whose strength and sign can shift across granularity levels. Along a
granular-ball hierarchy, observed label distributions are split by scale so
that a distinct manifold is estimated at every level.
\item We propose scale-matched manifold regularization, pairing each
manifold strictly with its corresponding prediction component. Direct
regularization of nested group-mean predictions subjects coarse components
to redundant penalties from finer manifolds; our scale-matched formulation
removes this interference.
\item We evaluate \method{} against ten LDL baselines on 16 benchmark
datasets under nested cross-validation, achieving the best mean rank on all
six metrics. Controlled ablations confirm consistent gains from both
scale-specific manifolds and scale matching, and operator analysis uncovers
persistent cross-scale sign reversals on real datasets.
\end{itemize}

The remainder of this paper is organized as follows.
Section~\ref{sec:related} reviews related work, and
Section~\ref{sec:preliminaries} introduces the label distribution manifold and
the granular-ball hierarchy. Section~\ref{sec:method} presents \method{}.
Section~\ref{sec:experiments} reports the experimental results, and
Section~\ref{sec:conclusion} concludes the paper.

%% file: sections/2_related_work.tex
\section{Related Work}
\label{sec:related}

Existing LDL studies span general predictive models, methods that exploit
label correlations, and recent work that brings granular computing and
multiscale analysis into LDL. We review these three lines of research below
and highlight how \method{} differs from them.

\subsection{Label Distribution Learning}

LDL originated in facial age estimation, where the label distribution of a
face covers neighboring ages and reflects the gradual change of facial
appearance \citep{agefaces}. It was later formalized as a general learning
paradigm together with several classic algorithms \citep{geng2016}. Among
them, PT-SVM turns label distributions into weighted single-label examples,
and AA-$k$NN predicts a new sample's label distribution by averaging those
of its nearest neighbors. LCR-LDL takes a similar approach but lets the
neighbors contribute unequally. It represents the new sample as a linear
combination of its neighbors in feature space and uses the positive
coefficients to reconstruct its label distribution \citep{xu2020lcrldl}.
Another classic algorithm, SA-BFGS, trains a maximum-entropy model by
minimizing the Kullback--Leibler (KL) divergence between the observed and
predicted distributions. Since this model always outputs a valid label
distribution, many later studies retain it as the base predictor and add
regularization terms to capture label structure
\citep{edllrl,ldlldm,ldlpldm2025,ldlfc}.

Other studies improve the representation of each sample. LDML applies
manifold learning to obtain lower-dimensional features \citep{ldml2023}.
LSE-LDL jointly selects features and predicts label distributions while
keeping samples with similar label distributions close in the latent
space \citep{xu2019lseldl}. LDL-LIFT-SAP instead places structural anchor points between pairs of
cluster prototypes, using each sample's distance and direction relative to
those anchors to construct label-specific features \citep{xu2027liftsap}.

On the output side, CDL-LD predicts an overall intensity measure alongside
the relative label distribution \citep{cdlld2025}, and LDL-LRR uses the
ranking of labels within each distribution as additional supervision
\citep{ldllrr}.

\subsection{Label Correlation Learning in LDL}

Many LDL methods distinguish global from local correlations according to
which samples share a given label relationship. Global methods assume that
the relationship holds across all samples. They link the parameters of correlated
labels \citep{ldllc}, learn common and label-specific features \citep{ldlsf},
model label relations with a graph \citep{gldl2024}, or impose low-rank
structure in an auxiliary multi-label task \citep{mlcldl2024}. Local methods
recognize that label relationships can vary across samples. For example,
LDL-SCL clusters similar samples and encodes each sample's relation to the
cluster centers as additional features \citep{ldlscl}, while EDL-LRL
encourages the predictions within each cluster to be low-rank \citep{edllrl}.
Hybrid methods combine both views: LDL-LCLR refines a global low-rank matrix
on each cluster \citep{ldllclr2019}, and LDL-HVLC uses local correlations to
build extra features while global correlations regularize the predictions
\citep{ldlhvlc2024}.

Locality can also operate in the label space. In the incomplete-label
setting, IncomLDL-LCD recovers missing description degrees by splitting
label correlations into a sparse component, identifying which partner
labels aid each target, and a low-rank component capturing shared
structure \citep{xu2025incomldl}. By contrast, \method{} decomposes both
observed and predicted distributions across a hierarchy of sample groups,
separating between-group variation from within-group variation.

Label manifolds take a linear reconstruction view, estimating each label
from the remaining labels across all samples or within a local group and
using the resulting weights to regularize predictions. LDL-LDM learns one global
manifold from all samples and a local manifold from each $k$-means cluster,
using both to regularize every prediction \citep{ldlldm}. Local manifolds
depend strongly on how samples are grouped, so later studies have focused on
improving the grouping. LDL-PLDM recursively splits samples as long as the
reconstruction error drops and uses the manifolds of the final clusters
\citep{ldlpldm2025}. LDL-FC and LDL-FCC introduce fuzzy memberships so that
each sample can follow several local manifolds to different degrees
\citep{ldlfc}. More recently, Gaussian mixture components have been used to
form soft groups for local manifolds \citep{gcldl2026}, and structured
manifold subspaces have been combined with label distributions to model
global and local correlations \citep{smsldl2025}.

Despite increasingly flexible partitioning schemes, existing manifold
methods share the same training inputs and regularization targets
(Table~\ref{tab:paradigm-comparison}). Each manifold is fitted directly to
raw sample distributions and applied to complete predictions. Because
every raw distribution blends its group mean with the sample's local
deviation, a single set of weights cannot faithfully represent inter-group
and intra-group relationships when they disagree, as in
Figure~\ref{fig:motivation}. Penalizing complete predictions with
finer-scale manifolds also subjects coarse group structure to repeated
penalties from operators learned at finer resolutions.

\begin{table}[pos=!htbp]
\centering
\footnotesize
\setlength{\tabcolsep}{4pt}
\renewcommand{\arraystretch}{1.14}
\caption{Inputs to manifold learning and targets of regularization.}
\label{tab:paradigm-comparison}
\begin{tabular}{@{}>{\raggedright\arraybackslash}p{0.225\linewidth}>{\raggedright\arraybackslash}p{0.405\linewidth}>{\raggedright\arraybackslash}p{0.32\linewidth}@{}}
\toprule
Method & Data used to learn one manifold & Predictions the manifold regularizes \\
\midrule
LDL-LDM \citep{ldlldm}, global & Individual label distributions of all samples & Complete predictions of all samples \\
LDL-LDM \citep{ldlldm}, local & Individual label distributions in one $k$-means cluster & Complete predictions of the samples in that cluster \\
LDL-PLDM \citep{ldlpldm2025} & Individual label distributions in one final cluster after recursive splitting & Complete predictions of the samples in that cluster \\
LDL-FC / LDL-FCC \citep{ldlfc} & Individual label distributions weighted by membership in one fuzzy cluster & Complete predictions of all samples, weighted by membership in that cluster \\
\midrule
\method{} (ours) & Coarsest group means, or deviations from parent-group means at each finer scale & Corresponding group means or deviations of the predictions \\
\bottomrule
\end{tabular}
\end{table}

\subsection{Granular Computing and Multiscale Learning}

Granular computing organizes data into granules at multiple levels of detail,
allowing a problem to be examined from its overall structure down to fine
distinctions \citep{yao2013granular}. Existing granular LDL studies differ in
what they divide into granules and how they use them, as summarized in
Table~\ref{tab:granularity-objects}. AGLDL groups description degrees into
coarse intervals before refining them back into label distributions
\citep{agldl2025}, RG4LDL coarsens features step by step to extract latent
representations \citep{rg4ldl2025}, and MSLP combines neighborhoods of
different sizes to build a label embedding \citep{mslp2018}. Other studies
divide the samples themselves into adaptive granular balls \citep{gbc2019} or
multi-level neighborhoods. Both forms of sample granules are used to select
features \citep{gbldlfs2023,gsfs2026,ldlhng2024}. However, these granular LDL
methods focus on label supervision, feature extraction, or feature selection,
leaving aside how sample hierarchies can model label correlations across
scales. Nested granular balls offer a direct way to separate scale-dependent label
structure: coarse balls summarize differences across broad groups, and
finer balls expose variation within each group.

\begin{table}[pos=!htbp]
\centering
\footnotesize
\setlength{\tabcolsep}{4pt}
\renewcommand{\arraystretch}{1.14}
\caption{Objects of granularity and their roles in LDL.}
\label{tab:granularity-objects}
\begin{tabular}{@{}>{\raggedright\arraybackslash}p{0.23\linewidth}>{\raggedright\arraybackslash}p{0.32\linewidth}>{\raggedright\arraybackslash}p{0.40\linewidth}@{}}
\toprule
Method & Object of granularity & Role in learning \\
\midrule
AGLDL \citep{agldl2025} & Label description degrees & Learns coarse labels that are later refined into label distributions \\
RG4LDL \citep{rg4ldl2025} & Feature representations & Extracts latent features for predicting label distributions \\
MSLP \citep{mslp2018} & Neighborhoods in the feature and label spaces & Preserves local structure in a label embedding \\
Granular-ball feature selection \citep{gbldlfs2023,gsfs2026} & Granular balls of samples & Selects features with fuzzy rough sets \\
FHSNG \citep{ldlhng2024} & Multi-level neighborhood granules of samples & Fuses feature scores from all levels into one ranking \\
\midrule
\method{} (ours) & Nested granular balls of samples & Decomposes label distributions and predictions into matched scale components for manifold learning and regularization \\
\bottomrule
\end{tabular}
\end{table}

A closely related idea appears in multiscale signal analysis, which
represents data as a coarse approximation plus incremental detail at finer
resolutions \citep{mallat1989}. Tree-based wavelets adapt this
decomposition to hierarchically partitioned data so that each finer level
encodes only the variation omitted by coarser partitions
\citep{gavish2010}. \method{} brings the same orthogonal-detail principle
to label manifolds: decomposing both observed distributions and
predictions along a shared granular-ball hierarchy ensures that each
manifold regularizes exclusively the residual variation introduced at its
scale.

%% file: sections/3_preliminaries.tex
\section{Preliminaries}
\label{sec:preliminaries}

We first introduce the notation and the base predictor, followed by the two
building blocks of our method. The label distribution manifold learns label
correlations from data and uses them to regularize the predictions, while the
granular-ball hierarchy organizes the training samples into nested groups from
coarse to fine.

\subsection{Notation and Label Distribution Learning}
\label{sec:prelim}

Let $\mathcal Y=\{y_1,\ldots,y_m\}$ ($m\ge 2$) be a set of $m$ labels and let
$\{(x_i,d_i)\}_{i=1}^n$ be a training set of $n$ samples, where $x_i\in\R^q$
is the feature vector of the $i$th sample and
$d_i=[d_{i1},\ldots,d_{im}]^\top$ is its label distribution. The description
degree $d_{ij}$ indicates how strongly label $y_j$ describes the $i$th sample,
and the degrees of every sample satisfy $d_{ij}\ge0$ and
$\sum_{j=1}^md_{ij}=1$. Let $X=[x_1,\ldots,x_n]^\top\in\R^{n\times q}$ denote
the feature matrix and $D=[d_1,\ldots,d_n]^\top\in\R^{n\times m}$ the label
distribution matrix. Each row of $D$ is the label distribution of one sample,
and each column $D_{:,j}$ collects the description degrees of label $y_j$
across all training samples. Given the training set, LDL aims to learn a model
that predicts the label distribution of an unseen instance.
Table~\ref{tab:notation} summarizes the main notation of this paper.

We use the maximum-entropy model \citep{geng2016} as the base predictor, which
assigns a linear score to each label and applies a softmax to the scores, so
every prediction is a valid label distribution:
\begin{equation}
\Dhat=\sigma(\tilde XW),\qquad
\Dhat_{ij}=\frac{\exp(\tilde x_i^\top W_{:,j})}
{\sum_{l=1}^m\exp(\tilde x_i^\top W_{:,l})},
\label{eq:softmax}
\end{equation}
where $\tilde X=[X,\ones_n]$ appends the all-ones vector $\ones_n$ so that
every label has an intercept, $\tilde x_i^\top$ is the $i$th row of $\tilde X$,
$W\in\R^{(q+1)\times m}$ contains the model parameters, and $\sigma$ applies
the softmax to each row. The model is trained to minimize the KL divergence
between the observed and predicted label distributions. This divergence
equals the cross-entropy $\CE(D,\Dhat)=-\sum_{i,j}D_{ij}\ln\Dhat_{ij}$ up to an
additive constant that does not depend on $W$, so the base objective combines
the cross-entropy with weight decay:
\begin{equation}
\mathcal L_{\mathrm{base}}(W)=\CE(D,\Dhat)+\frac{\lambda_w}{2}\Fnorm{W}^2,
\label{eq:base}
\end{equation}
where $\lambda_w>0$ is the weight-decay coefficient. Cross-entropy fits each predicted distribution to its observed target
individually. Because it does not account for co-variation among labels
across samples, we incorporate label correlations through a separate
regularizer on $\Dhat$ built from the label distribution manifold.

\begin{table}[t]
\centering
\footnotesize
\setlength{\tabcolsep}{5pt}
\renewcommand{\arraystretch}{1.12}
\caption{Main notation. Scale indices $t=1,\ldots,T$ run from coarse to fine across the $T$ retained granular levels, and $t=T+1$ denotes the sample view.}
\label{tab:notation}
\begin{tabular}{@{}ll@{}}
\toprule
Symbol & Meaning \\
\midrule
$n,\ q,\ m$ & Numbers of training samples, features, and labels \\
$X,\ D,\ \Dhat$ & Feature matrix ($n\times q$), observed and predicted label distributions ($n\times m$) \\
$W$ & Parameters of the maximum-entropy predictor ($(q+1)\times m$) \\
\midrule
$\tau,\ s,\ \mathcal F$ & Purity threshold, minimum ball size, and retained-level fractions \\
$\Proj_t$ & Group-mean projector at scale $t$ ($\Proj_0=0$, $\Proj_{T+1}=I_n$) \\
$\Delta_t$ & Scale-component projector ($\Delta_t=\Proj_t-\Proj_{t-1}$) \\
$B_t,\ \widehat B_t$ & Observed and predicted scale components ($B_t=\Delta_t D$, $\widehat B_t=\Delta_t\Dhat$) \\
$Z_t,\ R_t,\ L_t$ & Operator learned from $B_t$, residual matrix $I_m-Z_t$, and penalty matrix $R_t R_t^\top$ \\
$\Omega_t,\ \widetilde\Omega_t$ & Scale-matched and nested manifold penalties at scale $t$ \\
$\alpha,\ \beta$ & Weight-decay parameter ($\lambda_w=\alpha\sqrt n$) and manifold penalty weight \\
\bottomrule
\end{tabular}
\end{table}

\subsection{Label Distribution Manifold}
\label{sec:ldm}

The label distribution manifold, or label manifold for short, describes label
correlations through linear reconstruction \citep{ldlldm}. Adapting the reconstruction step of locally linear embedding (LLE)
\citep{lle2000}, it exchanges the roles of samples and labels: instead of
reconstructing each sample from its nearest neighbors, a label manifold
reconstructs each label from all remaining labels. Let $Z_{kj}$ denote the
weight of label $y_k$ in reconstructing label $y_j$. The description degrees of
label $y_j$ are then approximated as
\begin{equation*}
D_{:,j}\approx\sum_{k\ne j}Z_{kj}D_{:,k},\qquad
Z_{jj}=0,\qquad \ones_m^\top Z_{:,j}=1,\qquad j=1,\ldots,m .
\end{equation*}
The first constraint keeps label $y_j$ out of its own reconstruction, and the
second makes its reconstruction weights sum to one. Each weight $Z_{kj}$ can
be positive or negative, indicating whether a higher value of label $y_k$
raises or lowers the reconstructed value of label $y_j$. When $m=2$, these
two constraints uniquely fix $Z_{12}=Z_{21}=1$, so learning nontrivial label
correlations requires at least three labels.

In matrix form, the reconstruction of all labels reads $D\approx DZ$, where
$Z\in\R^{m\times m}$ is called the label-reconstruction operator, or simply the
operator. The operator encodes the label correlations, so learning a label
manifold amounts to estimating $Z$ from data. Given any matrix $Y$ with $m$
columns, whose rows can be label distributions, group means, or deviations
from group means, we estimate $Z$ by solving
\begin{equation}
\begin{aligned}
Z_\varepsilon(Y)=\argmin_{Z}\;&\Fnorm{Y-YZ}^2
+\sum_{j=1}^m\varepsilon_j\bigl\lVert Z_{:,j}\bigr\rVert_2^2\\
\text{s.t.}\;\;&Z_{jj}=0,\quad \ones_m^\top Z_{:,j}=1,\quad j=1,\ldots,m,
\end{aligned}
\label{eq:lle}
\end{equation}
where $\varepsilon=(\varepsilon_1,\ldots,\varepsilon_m)$ contains small positive
ridge parameters. They ensure a unique solution even when $Y$ is
rank-deficient, and this solution has a closed form. We set $\varepsilon_j=\rho\sum_{k\ne j}\lVert Y_{:,k}-Y_{:,j}\rVert_2^2$
(or $\rho$ if this sum is zero), where $\rho>0$ is a ridge multiplier, so that
the ridge term has the same relative strength for group means and for much
smaller deviations.

The learned operator then guides the predictions to follow the same
reconstruction as the training labels. Using the residual matrix $R=I_m-Z$,
the product $\Dhat R=\Dhat-\Dhat Z$ collects the reconstruction errors of all
predicted labels, and the manifold penalty sums their squares through the
penalty matrix $L$:
\begin{equation*}
\Fnorm{\Dhat R}^2=\Tr\bigl(\Dhat L\Dhat^\top\bigr),\qquad L=RR^\top .
\end{equation*}
The penalty is zero when every predicted label matches its reconstruction from
the other labels, and it grows as the predictions depart from the label
correlations encoded in $Z$.

Two modeling choices govern how this regularizer behaves: the matrix $Y$
from which $Z$ is estimated, and the prediction representation entering the
penalty. Existing global and local methods set $Y$ to the raw label
distributions of all samples or of a single cluster, then penalize the full
predictions of those samples \citep{ldlldm,ldlpldm2025}. In \method{}, both
choices are tied to a specific scale so that every operator regularizes
only its matched prediction component.

\subsection{Granular-Ball Hierarchy}
\label{sec:gb}

Granular-ball computing covers the data with balls of similar samples and
splits a ball further when its samples are not consistent enough
\citep{gbc2019}. In classification, this consistency is measured by purity,
which is the fraction of samples in a ball that share the most frequent label.
LDL assigns each sample a label distribution rather than a single label, so we
compute purity from the top-ranked label of each sample. For a ball
$\mathcal B\subseteq\{1,\ldots,n\}$, we define
\begin{equation}
h_i=\argmax_j d_{ij},\qquad
\operatorname{purity}(\mathcal B)=\frac{1}{|\mathcal B|}\max_j\bigl|\{i\in\mathcal B : h_i=j\}\bigr|,
\label{eq:purity}
\end{equation}
where $h_i$ is the top-ranked label of the $i$th sample and ties are broken by
the smallest label index.

We build the hierarchy from a single ball containing all training samples and
split one ball at a time. Given a purity threshold $\tau\in(0,1]$ and a
minimum ball size $s\ge 1$, a ball can be split into two valid children only
if it has purity below $\tau$ and at least $2s$ samples. At each step, we
pick the least pure eligible ball and divide its samples by $2$-means
clustering on their standardized training features, accepting the split if
both child balls contain at least $s$ samples. A ball whose split is rejected
stays unchanged and is not considered again. The process stops when no
eligible ball remains, and $K_{\mathrm{fine}}$ denotes the final number of
balls. Labels thus decide which ball is split next, while features decide how
its samples are divided.

Every accepted split replaces one ball with two disjoint child balls and leaves
the other balls unchanged, so the successive partitions form nested levels with
$1,2,\ldots,K_{\mathrm{fine}}$ balls. Each sample belongs to exactly one ball at
every level, and every finer ball lies inside a unique coarser ball. A finer
level can therefore be described by how its balls differ from the coarser balls
that contain them. Section~\ref{sec:method} selects several levels from this
nested sequence and uses their containment structure to separate the scales.

%% file: sections/4_method.tex
\section{Coarse-to-Fine Multiscale Label Distribution Manifolds}
\label{sec:method}

In this section, we present \method{} in detail, as illustrated in
Figure~\ref{fig:paradigm}. Using a single granular-ball hierarchy, we first
decompose both the training label distributions and the predictions into
orthogonal scale components and learn a separate label manifold from each
observed component. We then analyze why applying these manifolds directly to
nested group-mean predictions imposes redundant penalties on coarser components,
introduce scale-matched manifold regularization to remove this overlap, and
describe the optimization procedure and computational complexity.

\subsection{Decomposing Labels and Predictions Along a Common Hierarchy}
\label{sec:views}

The final number of balls $K_{\mathrm{fine}}$ varies across datasets, and
consecutive binary splits differ by only one ball. Rather than using every
split, we select a small set of scales relative to $K_{\mathrm{fine}}$.
Given a finite set of fractions $\mathcal F\subseteq(0,1]$ containing~$1$,
we retain the level with $\lceil fK_{\mathrm{fine}}\rceil$ balls for each
$f\in\mathcal F$ and count repeated levels only once. For example,
$K_{\mathrm{fine}}=5$ and $\mathcal F=\{0.25,0.5,1\}$ give the three
partitions with two, three, and five groups in Figure~\ref{fig:paradigm}(a).
We index the $T$ retained levels from coarse to fine. The \emph{view}
at scale~$t$ is the corresponding partition
$\mathcal S^{(t)}=\{S_1^{(t)},\ldots,S_{K_t}^{(t)}\}$ into $K_t$ groups.

Let $A_t\in\{0,1\}^{n\times K_t}$ be the membership matrix, with
$(A_t)_{ik}=1$ if sample~$i$ belongs to $S_k^{(t)}$ and $0$ otherwise.
The diagonal matrix of group sizes $N_t$, averaging matrix $P_t$, and
group-mean projector $\Proj_t$ are given by
\begin{equation}
N_t=A_t^\top A_t,\qquad P_t=N_t^{-1}A_t^\top,\qquad
\Proj_t=A_tP_t .
\label{eq:pool}
\end{equation}
For any matrix $Y$ with $n$ rows, $P_tY$ computes one mean per group
and $\Proj_tY$ assigns that mean to every member of the group.
Variation within the finest balls is preserved by appending a \emph{sample
view} in which each sample forms its own group, giving
$A_{T+1}=P_{T+1}=\Proj_{T+1}=I_n$.

We call the change from one view to the next a \emph{scale component}. With
$\Proj_0=0$, we define the component projector $\Delta_t$, label component
$B_t$, and prediction component $\widehat B_t$ by
\begin{equation}
\Delta_t=\Proj_t-\Proj_{t-1},\qquad
B_t=\Delta_tD,\qquad \widehat B_t=\Delta_t\Dhat,\qquad t=1,\ldots,T+1 .
\label{eq:trajectory}
\end{equation}
The first component represents each sample by its coarsest group mean
and therefore retains the overall mean. Every finer group has a unique
parent in the preceding retained view, even if several binary splits
separate the two views. A row of a finer component is the difference between a child mean and its
parent mean. Both means sum to one over labels, so each difference row sums
to zero; within every parent group, the size-weighted average of these
differences is also zero. The final components $(I_n-\Proj_T)D$ and $(I_n-\Proj_T)\Dhat$
measure individual deviations from the means of the finest balls.

\begin{plainfigure}[htbp]
\centering
\includegraphics[width=\linewidth]{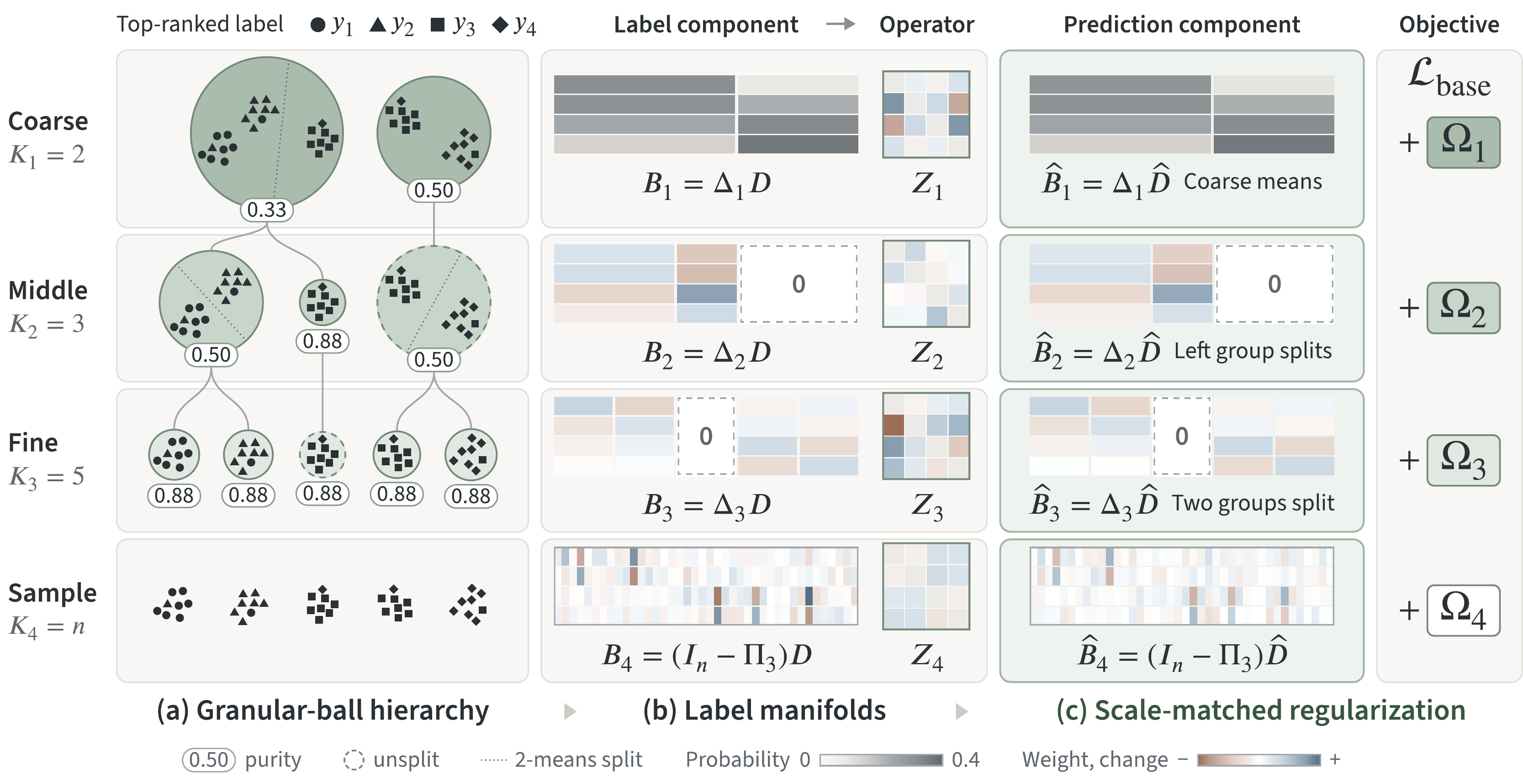}
\caption{Overview of \method{}. (a) Granular-ball splitting builds nested
views from coarse to fine, followed by the sample view. (b) Each scale
extracts an orthogonal label component $B_t$ from $D$ and learns an
operator $Z_t$. (c) Each $Z_t$ regularizes the matching prediction
component $\widehat B_t$ through a penalty $\Omega_t$ added to
$\mathcal L_{\mathrm{base}}$. For visual alignment with $Z_t$, $B_t$ and
$\widehat B_t$ are displayed with labels as rows and samples as columns.}
\label{fig:paradigm}
\end{plainfigure}

Each $\Proj_t$ replaces every sample by its group mean, so it acts as a
symmetric orthogonal projection onto vectors in $\R^n$ that are constant
within each group of view~$t$. Any vector constant on a parent group is also
constant on each child, making these subspaces nested as in Haar
decompositions on partition trees \citep{mallat1989,gavish2010}. This
nesting implies $\Proj_r\Proj_t=\Proj_{\min(r,t)}$. Taking differences
$\Delta_t=\Proj_t-\Proj_{t-1}$ therefore yields symmetric orthogonal
projectors satisfying $\Delta_t^2=\Delta_t$ and $\Delta_r\Delta_t=0$ for
$r\ne t$. For any matrix $Y$ with $n$ rows, distinct components $\Delta_r Y$
and $\Delta_t Y$ are thus orthogonal under the Frobenius inner product,
since $\Tr(Y^\top\Delta_r\Delta_t Y)=0$, and their sum telescopes to
$(\Proj_{T+1}-\Proj_0)Y=Y$. Setting $Y=D$ and $Y=\Dhat$ decomposes both the
observed distributions and the predictions into mutually orthogonal scale
components:
\begin{equation}
D=\sum_{t=1}^{T+1} B_t,\qquad
\Dhat=\sum_{t=1}^{T+1}\widehat B_t .
\label{eq:increments}
\end{equation}

\subsection{Learning a Label Manifold from Each Scale Component}
\label{sec:geometry}

For any fixed operator $Z$, the scale components
$B_t(I_m-Z)=\Delta_t D(I_m-Z)$ are mutually orthogonal and sum to
$D(I_m-Z)$ by~\eqref{eq:increments}, so their squared norms add:
\begin{equation*}
\Fnorm{D-DZ}^2=\sum_{t=1}^{T+1}\Fnorm{B_t(I_m-Z)}^2 .
\end{equation*}
Fitting $Z$ to $D$ therefore combines all scales in one reconstruction
loss. Fitting it to $\Proj_tD=\sum_{r=1}^t B_r$ still combines the first
$t$ scale components. Isolating scale~$t$ therefore requires solving~\eqref{eq:lle} directly on
$B_t$, with ridge parameters scaled to $B_t$ as in Section~\ref{sec:ldm},
which yields
\begin{equation}
Z_t=Z_\varepsilon(B_t),\qquad R_t=I_m-Z_t,\qquad L_t=R_tR_t^\top .
\label{eq:mainoperator}
\end{equation}
We fit one operator per scale component using all $n$ rows, so each group
mean or deviation contributes in proportion to the group's size. In
Figure~\ref{fig:paradigm}(a), only the left ball splits at the second view:
its children contribute their deviations from the left ball's mean, while
every row from the right ball is zero in $B_2$. Once the hierarchy is
built, $Z_t$ depends only on $B_t$, so variations at other scales do not
affect it.

The two-group example in Figure~\ref{fig:motivation}(a), treated as the
sole granular partition with ridge multiplier $\rho=10^{-3}$, illustrates
how strongly this separation affects the fitted weights. When fitted to all
four distributions, the weight of surprise in reconstructing happiness is
$+0.9502$, and it stays
positive even when fitted separately to each group's original distributions,
giving $+0.9682$ on the sad group and $+0.8814$ on the cheerful group. Fitting the group means and
within-group deviations separately instead gives $+0.9990$ and
$-0.9851$, respectively. On the within-group component $B_2$ of this
two-scale example, the reconstruction error $\Fnorm{B_2(I_m-Z)}$ across
all three labels falls from $0.2758$ with the global operator to
$0.0021$ with the operator $Z_2$ learned from $B_2$.

\subsection{Cross-Scale Overlap in Nested Manifold Penalties}
\label{sec:interference}

Suppose we apply each $Z_t$ to the group means $P_t\Dhat$ of its
own view, as shown in Figure~\ref{fig:scale-matching}(a). The means at
each finer scale then retain all the coarser components. Weighting each group's squared error by its size gives every sample the same
weight as in the operator fit. Repeating each group's mean across its
members via $\Proj_t=A_tP_t$ produces the same size-weighted sum of squared
errors, since $A_t^\top A_t=N_t$, yielding the penalty
\begin{equation}
\widetilde\Omega_t(W)
=\frac{\lambda_t}{2}\Fnorm{N_t^{1/2}P_t\Dhat R_t}^2
=\frac{\lambda_t}{2}\Fnorm{\Proj_t\Dhat R_t}^2 ,
\label{eq:omega}
\end{equation}
where $\lambda_t>0$ controls the strength of the constraint at scale~$t$.

Consider the first two views, where $\Proj_1=\Delta_1$ and
$\Proj_2=\Delta_1+\Delta_2$. Because $\Delta_1^\top\Delta_2=0$, the two
terms of the finer residual, $\Delta_1\Dhat R_2$ and
$\Delta_2\Dhat R_2$, are mutually orthogonal. Their squared norms
therefore add, and the two penalties satisfy
\begin{equation}
\widetilde\Omega_1+\widetilde\Omega_2
=\frac{\lambda_1}{2}\Fnorm{\Delta_1\Dhat R_1}^2
+\frac{\lambda_2}{2}\Fnorm{\Delta_1\Dhat R_2}^2
+\frac{\lambda_2}{2}\Fnorm{\Delta_2\Dhat R_2}^2 .
\label{eq:two-scale}
\end{equation}
The first two terms in~\eqref{eq:two-scale} constrain the same coarse
means $\Delta_1\Dhat$, once with the coarse manifold and again with the
finer one. In the two-group example of Figure~\ref{fig:motivation}(a), a shared
shift from happiness to surprise on both cheerful faces
changes the cheerful group mean in $\Delta_1\Dhat$, which enters both of the first
two terms. The third term stays fixed because the within-group
deviations are unchanged.

The same expansion holds at every view. Each group-mean projector expands as
$\Proj_t=\sum_{r=1}^t\Delta_r$, so the residual $\Proj_t\Dhat R_t$ splits
into the mutually orthogonal terms $\Delta_r\Dhat R_t$ for $r\le t$, and its
squared norm decomposes as
$\Fnorm{\Proj_t\Dhat R_t}^2=\sum_{r=1}^t\Fnorm{\Delta_r\Dhat R_t}^2$.
Multiplying by $\lambda_t/2$, summing across all $T+1$ views, and exchanging
the order of summation gives
\begin{equation}
\sum_{t=1}^{T+1}\widetilde\Omega_t(W)
=\frac12\sum_{r=1}^{T+1}\sum_{t=r}^{T+1}
\lambda_t\Fnorm{\Delta_r\Dhat R_t}^2 .
\label{eq:overlap}
\end{equation}
Thus, for any operators $Z_1,\ldots,Z_{T+1}$ and weights $\lambda_t>0$,
component~$r$ enters the penalties at all scales $t=r,\ldots,T+1$, so every
finer manifold also constrains it. Even when all scales share a single
operator $R_t=R$, component~$r$ receives the accumulated weight
$\sum_{t=r}^{T+1}\lambda_t$, weighting coarser components more heavily than
finer ones.

\subsection{Scale-Matched Manifold Regularization}
\label{sec:objective}

Subtracting parent means before applying each manifold removes this
cross-scale overlap, retaining only the diagonal terms $t=r$
in~\eqref{eq:overlap}. Each manifold then guides the prediction component
at its own scale, as shown in Figure~\ref{fig:scale-matching}(b).
We call this choice \emph{scale-matched manifold regularization} and
define the penalty at scale~$t$ as
\begin{equation}
\Omega_t(W)=\frac{\lambda_t}{2}\Fnorm{\Delta_t\Dhat R_t}^2
=\frac{\lambda_t}{2}\Fnorm{\Delta_t\Dhat-(\Delta_t\Dhat)Z_t}^2 .
\label{eq:bandpass}
\end{equation}
At the sample scale, $Z_{T+1}$ is learned from the deviations
$(I_n-\Proj_T)D$ and guides the corresponding deviations $(I_n-\Proj_T)\Dhat$
of individual predictions from the means of their finest balls. Shifting all
predictions inside a ball by the same amount changes only the ball's mean and
not the deviations around it, so the sample-scale penalty is unaffected.

All scale components come from a single predictor $\Dhat=\sigma(\tilde XW)$,
so we optimize $W$ jointly across scales. Rather than tuning a separate weight for every scale, we tie all scales to
a common weight $\lambda_t=\beta>0$ alongside weight decay
$\lambda_w=\alpha\sqrt n$ in~\eqref{eq:base}, and minimize
\begin{equation}
\mathcal L(W)
=\CE(D,\Dhat)+\frac{\alpha\sqrt n}{2}\Fnorm{W}^2
+\frac{\beta}{2}\sum_{t=1}^{T+1}\Fnorm{\Delta_t\Dhat R_t}^2 .
\label{eq:objective}
\end{equation}
Both the cross-entropy and the manifold penalty sum over all $n$
training samples; dividing the objective by $n$ yields an effective
weight-decay coefficient of $\alpha/\sqrt n$, allowing a single grid of
$\alpha$ across datasets of different sizes.

When all scale components share a single operator $Z_t=Z$ and equal
weights, their penalties collapse into a single penalty on the full
predictions. The terms $\Delta_t\Dhat(I_m-Z)$ are mutually orthogonal and
sum to $\Dhat(I_m-Z)$ by~\eqref{eq:increments}, so
\begin{equation}
\sum_{t=1}^{T+1}\Omega_t(W)
=\frac{\beta}{2}\sum_{t=1}^{T+1}\Fnorm{\Delta_t\Dhat(I_m-Z)}^2
=\frac{\beta}{2}\Fnorm{\Dhat(I_m-Z)}^2 .
\label{eq:sharedreduction}
\end{equation}
Equation~\eqref{eq:sharedreduction} shows that learning distinct
operators across scales is what separates \method{} from a single
full-prediction manifold penalty; Section~\ref{sec:mechanism-ablations}
uses this shared-operator reduction together with the nested
formulation~\eqref{eq:omega} as two mechanism controls for \method{}.

\subsection{Optimization and Computational Complexity}
\label{sec:optimization}

We learn the hierarchy and the label manifolds once from the training
data and hold them fixed while optimizing $W$. Each component projector
satisfies $\Delta_t^\top\Delta_t=\Delta_t$, so the gradient of the
manifold penalty with respect to the predictions is
\begin{equation}
G=\frac{\partial}{\partial\Dhat}\sum_{t=1}^{T+1}\Omega_t
=\beta\sum_{t=1}^{T+1}\Delta_t\Dhat L_t .
\label{eq:bandgradient}
\end{equation}
Let $\dhat_i$ and $g_i$ denote the predicted distribution and the
corresponding gradient for sample~$i$, with
$\Dhat=[\dhat_1,\ldots,\dhat_n]^\top$ and $G=[g_1,\ldots,g_n]^\top$.
Through the softmax Jacobian $\mathcal J_i=\diag(\dhat_i)-\dhat_i\dhat_i^\top$,
the gradient with respect to the linear scores $\tilde x_i^\top W$ receives
the contribution $\mathcal J_i g_i$; combining it with the cross-entropy and
weight decay yields
\begin{equation}
\nabla_W\mathcal L
=\sum_{i=1}^n\tilde x_i
\bigl(\dhat_i-d_i+\mathcal J_i g_i\bigr)^\top
+\alpha\sqrt n\,W .
\label{eq:gradient}
\end{equation}
We minimize~\eqref{eq:objective} from $W=0$ via preconditioned L-BFGS-B, as
summarized in Algorithm~\ref{alg:cfmldm}.

\begin{algorithm}[H]
\caption{Training and prediction with \method{}}
\label{alg:cfmldm}
\algsetup{indent=1.5em}
\renewcommand{\algorithmicrequire}{\textbf{Input}}
\renewcommand{\algorithmicensure}{\textbf{Output}}
\begin{algorithmic}[1]
\REQUIRE Training data $(X,D)$, hierarchy settings $(\tau,s,\mathcal F)$, ridge multiplier $\rho$, weights $(\alpha,\beta)$
\STATE Build the granular-ball hierarchy with $(\tau,s)$ and retain the $T$ levels specified by $\mathcal F$
\STATE Append the sample view, set $\Proj_0=0$, $\Proj_{T+1}=I_n$, and define $\Delta_t$ by~\eqref{eq:trajectory}
\STATE For each $t=1,\ldots,T+1$, learn $Z_t=Z_\varepsilon(\Delta_tD)$ and set $R_t=I_m-Z_t$, $L_t=R_tR_t^\top$
\STATE Initialize $W\gets 0$ and set $\lambda_w\gets\alpha\sqrt n$
\REPEAT
  \STATE $\Dhat\gets\sigma(\tilde XW)$
  \STATE $\mathcal L\gets\mathcal L_{\mathrm{base}}(W)+\frac{\beta}{2}\sum_{t=1}^{T+1}\lVert\Delta_t\Dhat R_t\rVert_F^2$
  \STATE Update $W$ by preconditioned L-BFGS-B using $\mathcal L$ and $\nabla_W\mathcal L$ from~\eqref{eq:gradient}
\UNTIL{the solver converges or reaches a preset limit}
\ENSURE Fitted $W$ and prediction rule $\dhat(x)^\top=\sigma([x^\top,1]W)$
\end{algorithmic}
\end{algorithm}

\afterpage{\suppressfloats[t]}
We now analyze the computational complexity of \method{} across training and
prediction, with $J=T+1$ denoting the total number of views. Once the
hierarchy is built, forming the $J$ label components costs $O(Jnm)$, and
solving the $m$ constrained least-squares subproblems of size $m-1$
in~\eqref{eq:lle} per component takes $O(Jnm^3+Jm^4)$ in total using the
closed-form solver. In each optimization
iteration, group averaging evaluates every component in $O(nm)$ time without
forming a dense $n\times n$ projector, so each joint objective and gradient
evaluation costs $O(nqm+Jnm^2)$, which is linear in $n$ for fixed $q$, $m$,
and $J$. At test time, predicting a new instance $x$ requires only the fitted
parameters $W$ via $\dhat(x)^\top=\sigma([x^\top,1]W)$, keeping the prediction
cost at $O(qm)$ per instance, the same as the base model.

%% file: sections/5_experiments.tex
\section{Experiments}
\label{sec:experiments}

In this section, we evaluate \method{} against ten representative LDL
algorithms across 16 benchmark datasets under nested cross-validation,
examine how the learned label-reconstruction weights evolve across scales,
isolate the contributions of multiscale manifolds and scale matching through
ablation, and analyze sensitivity to the regularization hyperparameters.

\subsection{Datasets and Evaluation Metrics}
\label{sec:datasets}
\label{sec:metrics}

As summarized in Table~\ref{tab:dataset-statistics}, the 16 benchmark datasets
span five application domains. Nine of them come from yeast gene expression
experiments that share the same genes and features while recording normalized
expression levels across distinct time-course conditions. The remaining seven benchmarks cover four domains with higher-dimensional
features: observer semantic ratings of facial expressions (JAFFE
\citep{lyons1997jaffe} and SBU\_3DFE), user rating distributions (Movie),
facial beauty ratings (M2B and SCUT\_FBP), and visual sentiment
distributions (Twitter\_LDL and Emotion6). For JAFFE and SBU\_3DFE, the
label distributions in the standard LDL benchmark \citep{geng2016} are
formed by normalizing observer semantic ratings to sum to one, so they
represent relative rating profiles rather than probabilities of mutually
exclusive emotions.

\begin{table}[pos=!htbp]
\centering
\footnotesize
\setlength{\tabcolsep}{12pt}
\renewcommand{\arraystretch}{1.00}
\caption{Statistics of the 16 datasets.}
\label{tab:dataset-statistics}
\begin{threeparttable}
\begin{tabular}{@{}llrrr@{}}
\toprule
Dataset & Application & Instances & Features & Labels \\
\midrule
Yeast\_alpha\tnote{1} & Gene expression & 2,465 & 24 & 18 \\
Yeast\_cdc\tnote{1} & Gene expression & 2,465 & 24 & 15 \\
Yeast\_cold\tnote{1} & Gene expression & 2,465 & 24 & 4 \\
Yeast\_diau\tnote{1} & Gene expression & 2,465 & 24 & 7 \\
Yeast\_dtt\tnote{1} & Gene expression & 2,465 & 24 & 4 \\
Yeast\_elu\tnote{1} & Gene expression & 2,465 & 24 & 14 \\
Yeast\_heat\tnote{1} & Gene expression & 2,465 & 24 & 6 \\
Yeast\_spo\tnote{1} & Gene expression & 2,465 & 24 & 6 \\
Yeast\_spoem\tnote{1} & Gene expression & 2,465 & 24 & 2 \\
\midrule
JAFFE\tnote{2} & Facial expression & 213 & 243 & 6 \\
SBU\_3DFE\tnote{1} & Facial expression & 2,500 & 243 & 6 \\
Movie\tnote{1} & Movie ratings & 7,755 & 1,869 & 5 \\
M2B\tnote{3} & Facial beauty & 1,240 & 250 & 5 \\
SCUT\_FBP\tnote{3} & Facial beauty & 1,500 & 300 & 5 \\
Twitter\_LDL\tnote{4} & Visual sentiment & 10,045 & 168 & 8 \\
Emotion6\tnote{5} & Visual sentiment & 1,980 & 168 & 7 \\
\bottomrule
\end{tabular}
\begin{tablenotes}[flushleft]
\scriptsize\raggedright
\item[1] From \citet{geng2016}; available at \url{http://palm.seu.edu.cn/xgeng/LDL/index.htm}.
\item[2] Original dataset from \citet{lyons1997jaffe}; normalized LDL benchmark version from \citet{geng2016}, available at \url{http://palm.seu.edu.cn/xgeng/LDL/index.htm}.
\item[3] From \citet{beautyldl2017}; processed data available at \url{https://github.com/SpriteMisaka/PyLDL}.
\item[4] From \citet{visualsentiment2017}; processed data available at \url{https://github.com/SpriteMisaka/PyLDL}.
\item[5] From \citet{emotion62015}; processed data available at \url{https://github.com/SpriteMisaka/PyLDL}.
\end{tablenotes}
\end{threeparttable}
\end{table}

Following standard practice in LDL \citep{geng2016}, we evaluate predictions
using four distance metrics and two similarity metrics, defined for a single
sample in Table~\ref{tab:metrics}, where lower distances and higher
similarities indicate better accuracy. Among the distances, Chebyshev captures
the worst-case absolute error across labels, Clark and Canberra emphasize
relative discrepancies on small description degrees, and KL divergence
quantifies the excess cross-entropy of a prediction over the target entropy.
Among the similarity measures, Cosine evaluates directional alignment and
Intersection quantifies distributional overlap. Within each fold, we
average these scores over all test samples and report the mean and standard
deviation across folds.

\begin{table}[pos=!htbp]
\centering
\footnotesize
\renewcommand{\arraystretch}{1.6}
\caption{Evaluation metrics for a target label distribution $d$ and a
prediction $\dhat$. Arrows indicate whether lower ($\downarrow$) or
higher ($\uparrow$) values are better.}
\label{tab:metrics}
\begin{tabular}{@{}lll@{\hspace{2.2em}}lll@{}}
\toprule
Metric & Formula & & Metric & Formula & \\
\midrule
Chebyshev & $\displaystyle\max_{1\le j\le m}\,\lvert d_j-\dhat_j\rvert$ & $\downarrow$ &
KL divergence & $\displaystyle\sum_{j=1}^m d_j\ln\frac{d_j}{\dhat_j}$ & $\downarrow$ \\
Clark & $\displaystyle\Bigl(\sum_{j=1}^m\frac{(d_j-\dhat_j)^2}{(d_j+\dhat_j)^2}\Bigr)^{1/2}$ & $\downarrow$ &
Cosine & $\displaystyle\frac{\sum_{j=1}^m d_j\dhat_j}{\lVert d\rVert_2\,\lVert\dhat\rVert_2}$ & $\uparrow$ \\
Canberra & $\displaystyle\sum_{j=1}^m\frac{\lvert d_j-\dhat_j\rvert}{d_j+\dhat_j}$ & $\downarrow$ &
Intersection & $\displaystyle\sum_{j=1}^m\min(d_j,\dhat_j)$ & $\uparrow$ \\
\bottomrule
\end{tabular}
\end{table}

\FloatBarrier
\subsection{Comparison Methods and Experimental Protocol}
\label{sec:protocol}

We benchmark \method{} against ten LDL algorithms spanning three
methodological families. Four methods construct label manifolds directly
from individual sample distributions: LDL-LDM combines global and local
manifolds \citep{ldlldm}, LDL-PLDM recursively partitions training samples
and fits a manifold per final cluster \citep{ldlpldm2025}, and LDL-FC and
LDL-FCC weight local manifolds by fuzzy cluster memberships \citep{ldlfc}.
Five methods model alternative label or sample structures: LDL-SCL encodes
local sample correlations \citep{ldlscl}, EDL-LRL imposes cluster-wise
low-rank constraints \citep{edllrl}, CDL-LD predicts an overall intensity
measure alongside each distribution \citep{cdlld2025}, AGLDL learns from
adaptive-grained label intervals \citep{agldl2025}, and LDL-LRR preserves
label ranking relations \citep{ldllrr}. We also include the maximum-entropy
baseline SA-BFGS \citep{geng2016}.

All eleven methods are evaluated under nested cross-validation on the same
ten fixed outer folds. For the nine methods with tunable hyperparameters,
each outer training set is split into three shared inner validation folds,
and candidate settings are chosen by minimizing the mean validation KL
divergence. Each selected model is then refitted on the full outer training
set and evaluated on the held-out test fold across all six metrics. The two
fixed-parameter baselines, EDL-LRL and SA-BFGS, are fitted directly on each
outer training set. For dataset-level comparisons, we round each method's
ten-fold test mean to four decimal places before ranking, assigning average
ranks to ties, and use these ranks for the overall mean ranks and
statistical tests.

For \method{}, the granular-ball hierarchy and label-reconstruction operators
are learned solely from the training data of each inner or outer fit with
$\tau=0.6$, $s=4$, $\mathcal F=\{0.25,0.5,1\}$, and $\rho=10^{-3}$, while
$(\alpha,\beta)$ is chosen over a 63-point logarithmic grid spanning
$\alpha\in[10^{-3},1]$ and $\beta\in[10^{-3},10]$. The hierarchy adapts to
each training split, so the realized number of scale components ranges from
four on datasets such as SBU\_3DFE, SCUT\_FBP, Emotion6, and the Yeast
benchmarks down to two when the root ball does not split. In particular,
only the overall mean and sample deviations are formed across all ten outer
folds of Twitter\_LDL, where the root purity already exceeds $\tau$, and in
three outer folds of Movie, where $2$-means isolates a single sample below
the minimum ball size $s=4$.

\subsection{Results and Significance Analysis}
\label{sec:results}

Table~\ref{tab:result_main_metrics} reports the nested cross-validation
results on the seven non-Yeast benchmarks. Across the 42 dataset--metric
comparisons, \method{} achieves the best or tied-best score in 19 cases, and
stays within the top two scores on every benchmark for Cosine similarity and
on all but one for KL divergence. The clearest gains appear on datasets with
multi-level hierarchies, particularly SBU\_3DFE, Movie, SCUT\_FBP, and
Emotion6. On Twitter\_LDL, where high root purity leaves the root ball
unsplit, \method{} uses only two scale components and performs similarly to
the single-scale baselines.

\input{tables/tab_result_main_metrics_float}
\input{tables/tab_result_yeast_clark_canberra}

On the nine Yeast time-course datasets, Chebyshev, KL, Cosine, and
Intersection scores are very close across methods. Clark and Canberra distances separate the
methods more clearly because they emphasize relative errors on small
expression degrees. In Table~\ref{tab:result_yeast_clark_canberra},
\method{} achieves the best or tied-best score on eight of the nine datasets
for Clark and seven for Canberra, ranking first on average on both metrics.
The main exception is Yeast\_spoem, which has only two labels. As discussed
in Section~\ref{sec:ldm}, the operator constraints then fix the same
reconstruction weights at every scale, so multiscale regularization reduces
to a single full-prediction penalty by~\eqref{eq:sharedreduction}.

We assess statistical significance across all 16 datasets with the Friedman
test on each metric. The test confirms significant differences
among the competing methods in every case, so we proceed with the post-hoc
Nemenyi test at the $0.05$ significance level. Figure~\ref{fig:cd-diagrams}
shows the resulting critical difference diagrams. Overall, \method{} ranks
first on all six metrics, followed by LDL-LDM and LDL-LRR. Among the
non-manifold baselines, \method{} significantly outperforms AGLDL and CDL-LD
on every metric, and achieves statistically significant gains over EDL-LRL,
SA-BFGS, and LDL-SCL on several metrics, most clearly on Canberra, KL
divergence, and Intersection. These gaps reflect the benefit of modeling
label correlations directly rather than omitting them as in SA-BFGS, relying
on low-rank assumptions as in EDL-LRL, or focusing on auxiliary intensity or
interval supervision as in CDL-LD and AGLDL.

Mean ranks give the order of the methods but not the size of their
differences, so we examine all 96 dataset--metric comparisons in
Figure~\ref{fig:rank-overview}. In Figure~\ref{fig:rank-overview}(a), each
curve shows the share of comparisons in which a method stays within a given
relative gap to the best score, with each similarity converted to one minus
its value. The curve of \method{} is never below any other curve. Our method
obtains the best score before rounding in 62 comparisons, stays within
$0.5\%$ of the best in 89, and never falls more than $2.4\%$ behind. LDL-LDM
and LDL-LRR follow closely, with 80 and 79 comparisons within $0.5\%$, while
each of the other eight methods falls more than $10\%$ behind at least once.
The rank distributions in Figure~\ref{fig:rank-overview}(b) show the same
pattern. The ranks of \method{} gather near first place, with 76 of the 96 in
the top three, while most other methods spread over a wide range.
Figure~\ref{fig:rank-overview}(c) breaks these ranks down by dataset and
metric. The rank of \method{} averaged over the six metrics reaches four or
higher only on Twitter\_LDL and Yeast\_spoem, where the hierarchy provides
little or no multiscale separation. The advantage of \method{} is therefore
broadly consistent across datasets and metrics.

Comparing \method{} with the four label-manifold baselines in
Table~\ref{tab:paradigm-comparison} further highlights the role of scale
decomposition. All four baselines learn manifolds directly from raw sample
distributions and regularize complete predictions, differing only in how
samples are grouped. In Figure~\ref{fig:cd-diagrams}, \method{} significantly
outperforms LDL-FC on every metric and LDL-FCC on all metrics except
Chebyshev, and maintains a clear rank advantage over LDL-PLDM throughout.
Although LDL-PLDM also partitions samples recursively from coarse to fine, it
learns manifolds only from the raw label distributions within its final
clusters. \method{} also achieves a better average rank than LDL-LDM on every
metric, with the clearest lead on Clark, Canberra, and KL divergence.
Separating coarse group means from finer deviations and regularizing each
component at its own scale thus yields consistent improvements over global,
local, fuzzy, and tree-partitioned manifolds fitted to raw distributions.

\begin{plainfigure}[!htbp]
\definecolor{mInk}{HTML}{2B3034}%
\definecolor{mSecondary}{HTML}{60676D}%
\definecolor{mAxis}{HTML}{A1A6AA}%
\definecolor{mOurs}{HTML}{C0271F}%
\centering
\begin{subfigure}[t]{0.48\textwidth}
\centering
\resizebox{0.97\linewidth}{!}{%
\begin{tikzpicture}[x=0.45cm,y=0.46cm,font=\fontfamily{SourceSansThree-LF}\fontsize{7.0}{7.8}\selectfont,text=mInk]
\draw[semithick,mSecondary] (0,3.62) -- (3.7742,3.62);
\draw[semithick,mSecondary] (0,3.52) -- (0,3.72);
\draw[semithick,mSecondary] (3.7742,3.52) -- (3.7742,3.72);
\node[above] at (1.8871,3.66) {CD = 3.774};
\draw[mSecondary] (0,2.65) -- (10,2.65);
\foreach \rank in {1,...,11}{
  \draw[mSecondary] ({11-\rank},2.56) -- ({11-\rank},2.74);
  \node[above] at ({11-\rank},2.73) {\rank};
}
\node[anchor=east] at (-0.15,3.12) {\color{mSecondary}worst};
\node[anchor=west] at (10.15,3.12) {\color{mSecondary}best};
\draw[mAxis] (1.5938,2.6500) -- (1.5938,1.0500) -- (-0.12,1.0500);
\node[anchor=east] at (-0.18,1.0500) {AGLDL (9.41)};
\draw[mAxis] (2.2188,2.6500) -- (2.2188,0.5500) -- (-0.12,0.5500);
\node[anchor=east] at (-0.18,0.5500) {CDL-LD (8.78)};
\draw[mAxis] (3.9062,2.6500) -- (3.9062,0.0500) -- (-0.12,0.0500);
\node[anchor=east] at (-0.18,0.0500) {LDL-FC (7.09)};
\draw[mAxis] (4.1562,2.6500) -- (4.1562,-0.4500) -- (-0.12,-0.4500);
\node[anchor=east] at (-0.18,-0.4500) {EDL-LRL (6.84)};
\draw[mAxis] (4.2188,2.6500) -- (4.2188,-0.9500) -- (-0.12,-0.9500);
\node[anchor=east] at (-0.18,-0.9500) {LDL-FCC (6.78)};
\draw[mAxis] (4.7188,2.6500) -- (4.7188,-1.4500) -- (-0.12,-1.4500);
\node[anchor=east] at (-0.18,-1.4500) {LDL-SCL (6.28)};
\draw[mAxis] (7.8750,2.6500) -- (7.8750,0.5500) -- (10.12,0.5500);
\node[anchor=west] at (10.18,0.5500) {LDL-LDM (3.12)};
\draw[mAxis] (7.8438,2.6500) -- (7.8438,0.0500) -- (10.12,0.0500);
\node[anchor=west] at (10.18,0.0500) {LDL-LRR (3.16)};
\draw[mAxis] (5.5938,2.6500) -- (5.5938,-0.4500) -- (10.12,-0.4500);
\node[anchor=west] at (10.18,-0.4500) {LDL-PLDM (5.41)};
\draw[mAxis] (4.9688,2.6500) -- (4.9688,-0.9500) -- (10.12,-0.9500);
\node[anchor=west] at (10.18,-0.9500) {SA-BFGS (6.03)};
\draw[mOurs,line width=1.1pt] (7.9062,2.6500) -- (7.9062,1.0500) -- (10.12,1.0500);
\node[anchor=west,text=mOurs] at (10.18,1.0500) {\fontseries{sb}\selectfont \method{} (3.09)};
\draw[mSecondary,line width=1.25pt] (4.1562,2.3000) -- (7.9062,2.3000);
\draw[mSecondary,line width=1.25pt] (2.2188,2.0800) -- (5.5938,2.0800);
\draw[mSecondary,line width=1.25pt] (1.5938,1.8600) -- (4.9688,1.8600);
\end{tikzpicture}}
\caption{}
\end{subfigure}
\hfill\begin{subfigure}[t]{0.48\textwidth}
\centering
\resizebox{0.97\linewidth}{!}{%
\begin{tikzpicture}[x=0.45cm,y=0.46cm,font=\fontfamily{SourceSansThree-LF}\fontsize{7.0}{7.8}\selectfont,text=mInk]
\draw[semithick,mSecondary] (0,3.62) -- (3.7742,3.62);
\draw[semithick,mSecondary] (0,3.52) -- (0,3.72);
\draw[semithick,mSecondary] (3.7742,3.52) -- (3.7742,3.72);
\node[above] at (1.8871,3.66) {CD = 3.774};
\draw[mSecondary] (0,2.65) -- (10,2.65);
\foreach \rank in {1,...,11}{
  \draw[mSecondary] ({11-\rank},2.56) -- ({11-\rank},2.74);
  \node[above] at ({11-\rank},2.73) {\rank};
}
\node[anchor=east] at (-0.15,3.12) {\color{mSecondary}worst};
\node[anchor=west] at (10.15,3.12) {\color{mSecondary}best};
\draw[mAxis] (2.1875,2.6500) -- (2.1875,1.0500) -- (-0.12,1.0500);
\node[anchor=east] at (-0.18,1.0500) {AGLDL (8.81)};
\draw[mAxis] (2.1875,2.6500) -- (2.1875,0.5500) -- (-0.12,0.5500);
\node[anchor=east] at (-0.18,0.5500) {CDL-LD (8.81)};
\draw[mAxis] (2.7500,2.6500) -- (2.7500,0.0500) -- (-0.12,0.0500);
\node[anchor=east] at (-0.18,0.0500) {EDL-LRL (8.25)};
\draw[mAxis] (3.5312,2.6500) -- (3.5312,-0.4500) -- (-0.12,-0.4500);
\node[anchor=east] at (-0.18,-0.4500) {SA-BFGS (7.47)};
\draw[mAxis] (3.6250,2.6500) -- (3.6250,-0.9500) -- (-0.12,-0.9500);
\node[anchor=east] at (-0.18,-0.9500) {LDL-FCC (7.38)};
\draw[mAxis] (3.6562,2.6500) -- (3.6562,-1.4500) -- (-0.12,-1.4500);
\node[anchor=east] at (-0.18,-1.4500) {LDL-FC (7.34)};
\draw[mAxis] (8.1562,2.6500) -- (8.1562,0.5500) -- (10.12,0.5500);
\node[anchor=west] at (10.18,0.5500) {LDL-LDM (2.84)};
\draw[mAxis] (8.0000,2.6500) -- (8.0000,0.0500) -- (10.12,0.0500);
\node[anchor=west] at (10.18,0.0500) {LDL-LRR (3.00)};
\draw[mAxis] (6.5625,2.6500) -- (6.5625,-0.4500) -- (10.12,-0.4500);
\node[anchor=west] at (10.18,-0.4500) {LDL-PLDM (4.44)};
\draw[mAxis] (5.3750,2.6500) -- (5.3750,-0.9500) -- (10.12,-0.9500);
\node[anchor=west] at (10.18,-0.9500) {LDL-SCL (5.62)};
\draw[mOurs,line width=1.1pt] (8.9688,2.6500) -- (8.9688,1.0500) -- (10.12,1.0500);
\node[anchor=west,text=mOurs] at (10.18,1.0500) {\fontseries{sb}\selectfont \method{} (2.03)};
\draw[mSecondary,line width=1.25pt] (5.3750,2.3000) -- (8.9688,2.3000);
\draw[mSecondary,line width=1.25pt] (3.5312,2.0800) -- (6.5625,2.0800);
\draw[mSecondary,line width=1.25pt] (2.1875,1.8600) -- (5.3750,1.8600);
\end{tikzpicture}}
\caption{}
\end{subfigure}
\par\medskip
\begin{subfigure}[t]{0.48\textwidth}
\centering
\resizebox{0.97\linewidth}{!}{%
\begin{tikzpicture}[x=0.45cm,y=0.46cm,font=\fontfamily{SourceSansThree-LF}\fontsize{7.0}{7.8}\selectfont,text=mInk]
\draw[semithick,mSecondary] (0,3.62) -- (3.7742,3.62);
\draw[semithick,mSecondary] (0,3.52) -- (0,3.72);
\draw[semithick,mSecondary] (3.7742,3.52) -- (3.7742,3.72);
\node[above] at (1.8871,3.66) {CD = 3.774};
\draw[mSecondary] (0,2.65) -- (10,2.65);
\foreach \rank in {1,...,11}{
  \draw[mSecondary] ({11-\rank},2.56) -- ({11-\rank},2.74);
  \node[above] at ({11-\rank},2.73) {\rank};
}
\node[anchor=east] at (-0.15,3.12) {\color{mSecondary}worst};
\node[anchor=west] at (10.15,3.12) {\color{mSecondary}best};
\draw[mAxis] (2.2188,2.6500) -- (2.2188,1.0500) -- (-0.12,1.0500);
\node[anchor=east] at (-0.18,1.0500) {CDL-LD (8.78)};
\draw[mAxis] (2.2500,2.6500) -- (2.2500,0.5500) -- (-0.12,0.5500);
\node[anchor=east] at (-0.18,0.5500) {AGLDL (8.75)};
\draw[mAxis] (2.8750,2.6500) -- (2.8750,0.0500) -- (-0.12,0.0500);
\node[anchor=east] at (-0.18,0.0500) {EDL-LRL (8.12)};
\draw[mAxis] (3.3438,2.6500) -- (3.3438,-0.4500) -- (-0.12,-0.4500);
\node[anchor=east] at (-0.18,-0.4500) {SA-BFGS (7.66)};
\draw[mAxis] (3.4062,2.6500) -- (3.4062,-0.9500) -- (-0.12,-0.9500);
\node[anchor=east] at (-0.18,-0.9500) {LDL-FC (7.59)};
\draw[mAxis] (3.5625,2.6500) -- (3.5625,-1.4500) -- (-0.12,-1.4500);
\node[anchor=east] at (-0.18,-1.4500) {LDL-FCC (7.44)};
\draw[mAxis] (8.1250,2.6500) -- (8.1250,0.5500) -- (10.12,0.5500);
\node[anchor=west] at (10.18,0.5500) {LDL-LDM (2.88)};
\draw[mAxis] (7.8438,2.6500) -- (7.8438,0.0500) -- (10.12,0.0500);
\node[anchor=west] at (10.18,0.0500) {LDL-LRR (3.16)};
\draw[mAxis] (6.9375,2.6500) -- (6.9375,-0.4500) -- (10.12,-0.4500);
\node[anchor=west] at (10.18,-0.4500) {LDL-PLDM (4.06)};
\draw[mAxis] (5.2188,2.6500) -- (5.2188,-0.9500) -- (10.12,-0.9500);
\node[anchor=west] at (10.18,-0.9500) {LDL-SCL (5.78)};
\draw[mOurs,line width=1.1pt] (9.2188,2.6500) -- (9.2188,1.0500) -- (10.12,1.0500);
\node[anchor=west,text=mOurs] at (10.18,1.0500) {\fontseries{sb}\selectfont \method{} (1.78)};
\draw[mSecondary,line width=1.25pt] (6.9375,2.3000) -- (9.2188,2.3000);
\draw[mSecondary,line width=1.25pt] (5.2188,2.0800) -- (8.1250,2.0800);
\draw[mSecondary,line width=1.25pt] (3.3438,1.8600) -- (6.9375,1.8600);
\draw[mSecondary,line width=1.25pt] (2.2188,1.6400) -- (5.2188,1.6400);
\end{tikzpicture}}
\caption{}
\end{subfigure}
\hfill\begin{subfigure}[t]{0.48\textwidth}
\centering
\resizebox{0.97\linewidth}{!}{%
\begin{tikzpicture}[x=0.45cm,y=0.46cm,font=\fontfamily{SourceSansThree-LF}\fontsize{7.0}{7.8}\selectfont,text=mInk]
\draw[semithick,mSecondary] (0,3.62) -- (3.7742,3.62);
\draw[semithick,mSecondary] (0,3.52) -- (0,3.72);
\draw[semithick,mSecondary] (3.7742,3.52) -- (3.7742,3.72);
\node[above] at (1.8871,3.66) {CD = 3.774};
\draw[mSecondary] (0,2.65) -- (10,2.65);
\foreach \rank in {1,...,11}{
  \draw[mSecondary] ({11-\rank},2.56) -- ({11-\rank},2.74);
  \node[above] at ({11-\rank},2.73) {\rank};
}
\node[anchor=east] at (-0.15,3.12) {\color{mSecondary}worst};
\node[anchor=west] at (10.15,3.12) {\color{mSecondary}best};
\draw[mAxis] (1.8750,2.6500) -- (1.8750,1.0500) -- (-0.12,1.0500);
\node[anchor=east] at (-0.18,1.0500) {AGLDL (9.12)};
\draw[mAxis] (2.5000,2.6500) -- (2.5000,0.5500) -- (-0.12,0.5500);
\node[anchor=east] at (-0.18,0.5500) {CDL-LD (8.50)};
\draw[mAxis] (3.7500,2.6500) -- (3.7500,0.0500) -- (-0.12,0.0500);
\node[anchor=east] at (-0.18,0.0500) {EDL-LRL (7.25)};
\draw[mAxis] (3.9062,2.6500) -- (3.9062,-0.4500) -- (-0.12,-0.4500);
\node[anchor=east] at (-0.18,-0.4500) {LDL-FC (7.09)};
\draw[mAxis] (4.1875,2.6500) -- (4.1875,-0.9500) -- (-0.12,-0.9500);
\node[anchor=east] at (-0.18,-0.9500) {LDL-FCC (6.81)};
\draw[mAxis] (4.7188,2.6500) -- (4.7188,-1.4500) -- (-0.12,-1.4500);
\node[anchor=east] at (-0.18,-1.4500) {LDL-SCL (6.28)};
\draw[mAxis] (7.9688,2.6500) -- (7.9688,0.5500) -- (10.12,0.5500);
\node[anchor=west] at (10.18,0.5500) {LDL-LDM (3.03)};
\draw[mAxis] (7.5000,2.6500) -- (7.5000,0.0500) -- (10.12,0.0500);
\node[anchor=west] at (10.18,0.0500) {LDL-LRR (3.50)};
\draw[mAxis] (5.1875,2.6500) -- (5.1875,-0.4500) -- (10.12,-0.4500);
\node[anchor=west] at (10.18,-0.4500) {LDL-PLDM (5.81)};
\draw[mAxis] (4.7500,2.6500) -- (4.7500,-0.9500) -- (10.12,-0.9500);
\node[anchor=west] at (10.18,-0.9500) {SA-BFGS (6.25)};
\draw[mOurs,line width=1.1pt] (8.6562,2.6500) -- (8.6562,1.0500) -- (10.12,1.0500);
\node[anchor=west,text=mOurs] at (10.18,1.0500) {\fontseries{sb}\selectfont \method{} (2.34)};
\draw[mSecondary,line width=1.25pt] (5.1875,2.3000) -- (8.6562,2.3000);
\draw[mSecondary,line width=1.25pt] (4.7188,2.0800) -- (7.9688,2.0800);
\draw[mSecondary,line width=1.25pt] (3.7500,1.8600) -- (7.5000,1.8600);
\draw[mSecondary,line width=1.25pt] (1.8750,1.6400) -- (5.1875,1.6400);
\end{tikzpicture}}
\caption{}
\end{subfigure}
\par\medskip
\begin{subfigure}[t]{0.48\textwidth}
\centering
\resizebox{0.97\linewidth}{!}{%
\begin{tikzpicture}[x=0.45cm,y=0.46cm,font=\fontfamily{SourceSansThree-LF}\fontsize{7.0}{7.8}\selectfont,text=mInk]
\draw[semithick,mSecondary] (0,3.62) -- (3.7742,3.62);
\draw[semithick,mSecondary] (0,3.52) -- (0,3.72);
\draw[semithick,mSecondary] (3.7742,3.52) -- (3.7742,3.72);
\node[above] at (1.8871,3.66) {CD = 3.774};
\draw[mSecondary] (0,2.65) -- (10,2.65);
\foreach \rank in {1,...,11}{
  \draw[mSecondary] ({11-\rank},2.56) -- ({11-\rank},2.74);
  \node[above] at ({11-\rank},2.73) {\rank};
}
\node[anchor=east] at (-0.15,3.12) {\color{mSecondary}worst};
\node[anchor=west] at (10.15,3.12) {\color{mSecondary}best};
\draw[mAxis] (1.6250,2.6500) -- (1.6250,1.0500) -- (-0.12,1.0500);
\node[anchor=east] at (-0.18,1.0500) {AGLDL (9.38)};
\draw[mAxis] (2.7812,2.6500) -- (2.7812,0.5500) -- (-0.12,0.5500);
\node[anchor=east] at (-0.18,0.5500) {CDL-LD (8.22)};
\draw[mAxis] (3.9062,2.6500) -- (3.9062,0.0500) -- (-0.12,0.0500);
\node[anchor=east] at (-0.18,0.0500) {EDL-LRL (7.09)};
\draw[mAxis] (4.1250,2.6500) -- (4.1250,-0.4500) -- (-0.12,-0.4500);
\node[anchor=east] at (-0.18,-0.4500) {LDL-FC (6.88)};
\draw[mAxis] (4.1250,2.6500) -- (4.1250,-0.9500) -- (-0.12,-0.9500);
\node[anchor=east] at (-0.18,-0.9500) {LDL-FCC (6.88)};
\draw[mAxis] (4.6250,2.6500) -- (4.6250,-1.4500) -- (-0.12,-1.4500);
\node[anchor=east] at (-0.18,-1.4500) {LDL-SCL (6.38)};
\draw[mAxis] (7.7500,2.6500) -- (7.7500,0.5500) -- (10.12,0.5500);
\node[anchor=west] at (10.18,0.5500) {LDL-LRR (3.25)};
\draw[mAxis] (7.6875,2.6500) -- (7.6875,0.0500) -- (10.12,0.0500);
\node[anchor=west] at (10.18,0.0500) {LDL-LDM (3.31)};
\draw[mAxis] (5.5312,2.6500) -- (5.5312,-0.4500) -- (10.12,-0.4500);
\node[anchor=west] at (10.18,-0.4500) {LDL-PLDM (5.47)};
\draw[mAxis] (4.7188,2.6500) -- (4.7188,-0.9500) -- (10.12,-0.9500);
\node[anchor=west] at (10.18,-0.9500) {SA-BFGS (6.28)};
\draw[mOurs,line width=1.1pt] (8.1250,2.6500) -- (8.1250,1.0500) -- (10.12,1.0500);
\node[anchor=west,text=mOurs] at (10.18,1.0500) {\fontseries{sb}\selectfont \method{} (2.88)};
\draw[mSecondary,line width=1.25pt] (4.6250,2.3000) -- (8.1250,2.3000);
\draw[mSecondary,line width=1.25pt] (4.1250,2.0800) -- (7.7500,2.0800);
\draw[mSecondary,line width=1.25pt] (2.7812,1.8600) -- (5.5312,1.8600);
\draw[mSecondary,line width=1.25pt] (1.6250,1.6400) -- (4.7188,1.6400);
\end{tikzpicture}}
\caption{}
\end{subfigure}
\hfill\begin{subfigure}[t]{0.48\textwidth}
\centering
\resizebox{0.97\linewidth}{!}{%
\begin{tikzpicture}[x=0.45cm,y=0.46cm,font=\fontfamily{SourceSansThree-LF}\fontsize{7.0}{7.8}\selectfont,text=mInk]
\draw[semithick,mSecondary] (0,3.62) -- (3.7742,3.62);
\draw[semithick,mSecondary] (0,3.52) -- (0,3.72);
\draw[semithick,mSecondary] (3.7742,3.52) -- (3.7742,3.72);
\node[above] at (1.8871,3.66) {CD = 3.774};
\draw[mSecondary] (0,2.65) -- (10,2.65);
\foreach \rank in {1,...,11}{
  \draw[mSecondary] ({11-\rank},2.56) -- ({11-\rank},2.74);
  \node[above] at ({11-\rank},2.73) {\rank};
}
\node[anchor=east] at (-0.15,3.12) {\color{mSecondary}worst};
\node[anchor=west] at (10.15,3.12) {\color{mSecondary}best};
\draw[mAxis] (1.3750,2.6500) -- (1.3750,1.0500) -- (-0.12,1.0500);
\node[anchor=east] at (-0.18,1.0500) {AGLDL (9.62)};
\draw[mAxis] (1.8125,2.6500) -- (1.8125,0.5500) -- (-0.12,0.5500);
\node[anchor=east] at (-0.18,0.5500) {CDL-LD (9.19)};
\draw[mAxis] (3.9688,2.6500) -- (3.9688,0.0500) -- (-0.12,0.0500);
\node[anchor=east] at (-0.18,0.0500) {EDL-LRL (7.03)};
\draw[mAxis] (4.0312,2.6500) -- (4.0312,-0.4500) -- (-0.12,-0.4500);
\node[anchor=east] at (-0.18,-0.4500) {LDL-FC (6.97)};
\draw[mAxis] (4.1875,2.6500) -- (4.1875,-0.9500) -- (-0.12,-0.9500);
\node[anchor=east] at (-0.18,-0.9500) {LDL-SCL (6.81)};
\draw[mAxis] (4.2188,2.6500) -- (4.2188,-1.4500) -- (-0.12,-1.4500);
\node[anchor=east] at (-0.18,-1.4500) {LDL-FCC (6.78)};
\draw[mAxis] (8.3750,2.6500) -- (8.3750,0.5500) -- (10.12,0.5500);
\node[anchor=west] at (10.18,0.5500) {LDL-LDM (2.62)};
\draw[mAxis] (7.8750,2.6500) -- (7.8750,0.0500) -- (10.12,0.0500);
\node[anchor=west] at (10.18,0.0500) {LDL-LRR (3.12)};
\draw[mAxis] (6.0938,2.6500) -- (6.0938,-0.4500) -- (10.12,-0.4500);
\node[anchor=west] at (10.18,-0.4500) {LDL-PLDM (4.91)};
\draw[mAxis] (4.6250,2.6500) -- (4.6250,-0.9500) -- (10.12,-0.9500);
\node[anchor=west] at (10.18,-0.9500) {SA-BFGS (6.38)};
\draw[mOurs,line width=1.1pt] (8.4375,2.6500) -- (8.4375,1.0500) -- (10.12,1.0500);
\node[anchor=west,text=mOurs] at (10.18,1.0500) {\fontseries{sb}\selectfont \method{} (2.56)};
\draw[mSecondary,line width=1.25pt] (6.0938,2.3000) -- (8.4375,2.3000);
\draw[mSecondary,line width=1.25pt] (4.6250,2.0800) -- (8.3750,2.0800);
\draw[mSecondary,line width=1.25pt] (4.1875,1.8600) -- (7.8750,1.8600);
\draw[mSecondary,line width=1.25pt] (3.9688,1.6400) -- (6.0938,1.6400);
\draw[mSecondary,line width=1.25pt] (1.3750,1.4200) -- (4.6250,1.4200);
\end{tikzpicture}}
\caption{}
\end{subfigure}
\caption{Nemenyi comparisons on 16 datasets for (a) Chebyshev,
(b) Clark, (c) Canberra, (d) KL divergence, (e) Cosine, and
(f) Intersection. Better mean ranks lie to the right, and thick bars
connect methods whose mean ranks differ by less than the critical
difference.}
\label{fig:cd-diagrams}
\end{plainfigure}

\begin{plainfigure}[!htbp]
\centering
\begin{subfigure}[t]{0.2854\linewidth}\centering
\includegraphics[width=\linewidth]{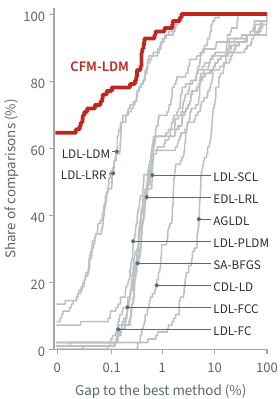}\caption{}
\end{subfigure}\hfill
\begin{subfigure}[t]{0.2915\linewidth}\centering
\includegraphics[width=\linewidth]{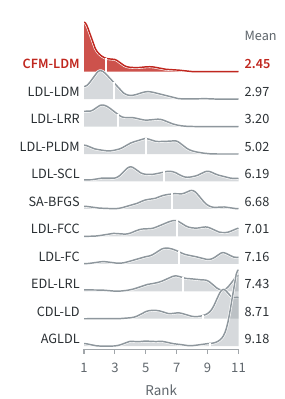}\caption{}
\end{subfigure}\hfill
\begin{subfigure}[t]{0.4081\linewidth}\centering
\includegraphics[width=\linewidth]{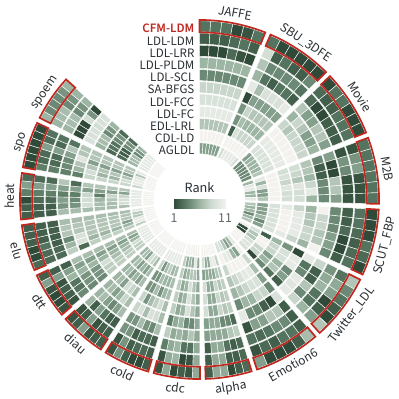}\caption{}
\end{subfigure}
\caption{Overview of the 96 dataset--metric comparisons: (a) share of
comparisons within a given relative gap to the best method, (b) smoothed
distribution of ranks with white lines at the means, and (c) all individual
ranks, where darker cells mark better ranks. In (c), the six cells of each
sector follow the metric order in Figure~\ref{fig:cd-diagrams} clockwise, and
the Yeast datasets are listed by suffix.}
\label{fig:rank-overview}
\end{plainfigure}

\subsection{Mechanism Analysis}
\label{sec:mechanism-ablations}

We next inspect how the learned reconstruction weights behave across scales
and run controlled ablations to separate the effects of multiscale
operators and scale matching.

\subsubsection{Label Reconstruction Across Scales}
Figure~\ref{fig:operator-scale} visualizes the reconstruction weights learned
from the four label components on the first outer training fold of three
benchmarks with distinct label semantics: Yeast\_alpha for gene-expression
time points, SBU\_3DFE for facial expression ratings, and SCUT\_FBP for ordinal beauty
ratings. Each column displays the weights reconstructing one label, and dots
mark entries whose signs reverse relative to the sample component. Across the
coarser components of the three datasets, $7\%$ to $50\%$ of all off-diagonal
weights flip sign relative to the sample scale.

Two consistent patterns appear across these domains. First, local continuity
among neighboring labels is largely preserved across scales: weights between
adjacent time points on Yeast\_alpha remain predominantly positive in every
component, and adjacent rating levels on SCUT\_FBP are likewise positive in
both the coarse and sample components. Second, relationships between more
distant labels or contrasting emotions frequently change sign across scales.
On Yeast\_alpha, the weight of time point~4 in reconstructing time
point~18 shifts from $0.38$ in the coarse component to negative values
across all three finer components. A sharper swing appears on SCUT\_FBP,
where the weight of rating~1 in reconstructing rating~3 flips from $-0.93$
at the coarse scale to $0.33$ at the sample scale. Similarly, on SBU\_3DFE,
the weight of surprise in reconstructing happiness drops from $0.52$ in the
coarse component to $-0.15$ in the sample component, echoing the motivating
example in Figure~\ref{fig:motivation}. In all three cases,
the sign reversal between the coarsest and sample components persists across
every one of the ten outer training folds, confirming that real LDL
benchmarks exhibit scale-dependent label relationships that a single shared
operator cannot capture simultaneously.

\begin{plainfigure}[!htbp]
\centering
\begin{subfigure}[t]{1.78in}\centering
\includegraphics{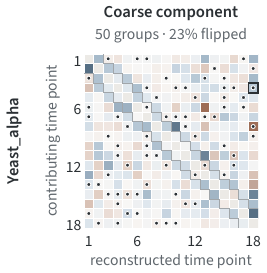}\caption{}
\end{subfigure}\hfill
\begin{subfigure}[t]{1.28in}\centering
\includegraphics{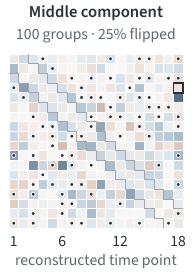}\caption{}
\end{subfigure}\hfill
\begin{subfigure}[t]{1.28in}\centering
\includegraphics{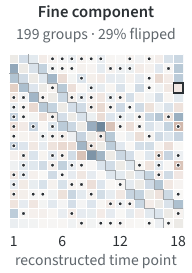}\caption{}
\end{subfigure}\hfill
\begin{subfigure}[t]{1.28in}\centering
\includegraphics{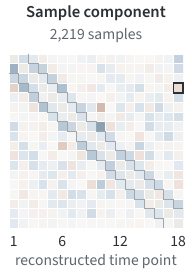}\caption{}
\end{subfigure}\hfill
\begin{minipage}[t]{0.62in}
\includegraphics{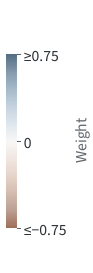}
\end{minipage}

\vspace{3pt}
\begin{subfigure}[t]{1.78in}\centering
\includegraphics{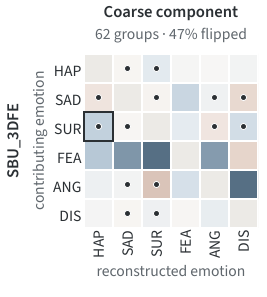}\caption{}
\end{subfigure}\hfill
\begin{subfigure}[t]{1.28in}\centering
\includegraphics{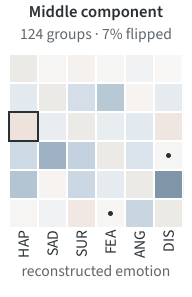}\caption{}
\end{subfigure}\hfill
\begin{subfigure}[t]{1.28in}\centering
\includegraphics{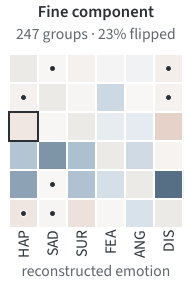}\caption{}
\end{subfigure}\hfill
\begin{subfigure}[t]{1.28in}\centering
\includegraphics{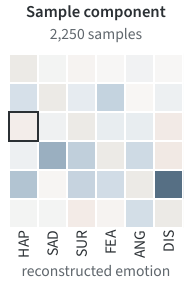}\caption{}
\end{subfigure}\hfill
\begin{minipage}[t]{0.62in}
\includegraphics{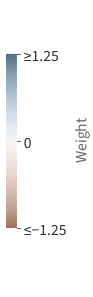}
\end{minipage}

\vspace{3pt}
\begin{subfigure}[t]{1.78in}\centering
\includegraphics{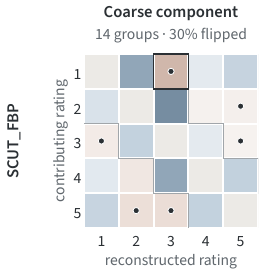}\caption{}
\end{subfigure}\hfill
\begin{subfigure}[t]{1.28in}\centering
\includegraphics{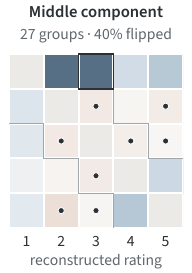}\caption{}
\end{subfigure}\hfill
\begin{subfigure}[t]{1.28in}\centering
\includegraphics{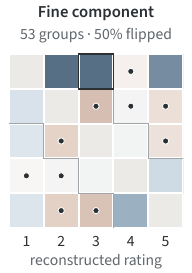}\caption{}
\end{subfigure}\hfill
\begin{subfigure}[t]{1.28in}\centering
\includegraphics{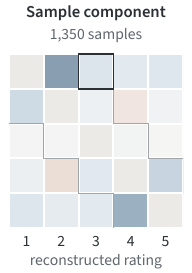}\caption{}
\end{subfigure}\hfill
\begin{minipage}[t]{0.62in}
\includegraphics{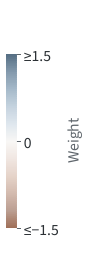}
\end{minipage}
\caption{Reconstruction weights learned from the four label components on
(a)--(d) Yeast\_alpha, (e)--(h) SBU\_3DFE, and (i)--(l) SCUT\_FBP, with
one color scale per row. Dots mark weights with signs opposite to the
sample component, gray lines enclose weights between adjacent time points
or rating levels, and boxes mark the three weights discussed in the text.}
\label{fig:operator-scale}
\end{plainfigure}

\subsubsection{Contributions of Multiscale Manifolds and Scale Matching}

Table~\ref{tab:mechanism-compact} separates the contributions of
multiscale operators and scale matching by comparing the full model
against two controlled variants tuned independently over the same
63-point $(\alpha,\beta)$ grid via inner validation. The
\emph{Shared} variant reuses the sample-component operator $Z_{T+1}$ at every
scale; by~\eqref{eq:sharedreduction}, its penalty reduces to a single
full-prediction manifold penalty on $\Dhat$, removing scale-specific
operators. The \emph{Nested} variant retains all scale-specific operators
from~\eqref{eq:mainoperator} but applies them to the nested group means
$\Proj_t\Dhat$ as in~\eqref{eq:omega}, changing the effective penalty matrix
on component~$r$ from $\beta L_r$ to $\beta\sum_{t=r}^{T+1}L_t$
by~\eqref{eq:overlap}.

\input{tables/tab_mechanism_compact}

Averaged across all 16 datasets, \method{} outperforms both Shared and
Nested on every metric (Table~\ref{tab:mechanism-compact}). Because the
nine Yeast tasks have small baseline KL divergences and the root
ball on Twitter\_LDL does not split, the
improvements from scale-specific operators and scale matching are most
pronounced on non-Yeast benchmarks with deeper hierarchies. Relative to
both controls, \method{} reduces KL divergence by about $0.0016$ on
Emotion6 and $0.0011$ on SCUT\_FBP, and also lowers KL divergence on
Movie. On SCUT\_FBP, it surpasses both variants across all six metrics,
aligning with the marked cross-scale weight reversals in
Figure~\ref{fig:operator-scale}(i)--(l).

\subsection{Parameter Sensitivity}
\label{sec:sensitivity}

Figure~\ref{fig:parameter-sensitivity} examines how inner-validation KL
divergence and Clark distance respond jointly to the weight-decay parameter
$\alpha$ and manifold penalty weight $\beta$. For each dataset, we average the
validation scores over the three inner folds and ten outer splits, compute the
percentage increase at each grid point relative to that dataset's grid minimum,
and report the median across the Yeast and non-Yeast groups.

Validation error is governed primarily by $\alpha$; across $\beta$,
performance stays flat over a wide interval. On the nine Yeast
datasets, both parameters cause only mild variation. On the higher-dimensional
non-Yeast datasets, very small values of $\alpha$ lead to under-regularization
and raise KL divergence, while overly large values lead to over-regularization
and degrade both KL divergence and Clark distance. In contrast, the manifold
weight $\beta$
exhibits a flat plateau across $[10^{-3},1]$ before excess manifold
regularization begins to raise error at $\beta=10$. In the stable region $\alpha\in[10^{-2},10^{-1}]$ and $\beta\in[10^{-3},1]$,
the median validation error stays within $0.5\%$ of the grid minimum on the
Yeast datasets and within $2.5\%$ on the non-Yeast datasets, showing that
\method{} performs reliably without delicate tuning of $\beta$.

\begingroup
\setlength{\textfloatsep}{6pt}
\begin{plainfigure}[!ht]
\centering
\captionsetup{font=small,skip=4pt}
\captionsetup[subfigure]{skip=1pt}
\begin{subfigure}[t]{0.30\linewidth}\centering
\includegraphics[width=\linewidth]{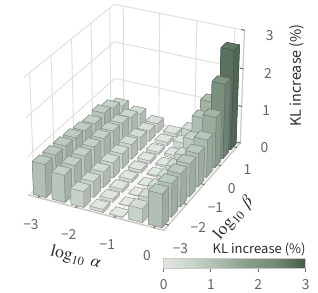}\caption{}
\end{subfigure}\hfill
\begin{subfigure}[t]{0.30\linewidth}\centering
\includegraphics[width=\linewidth]{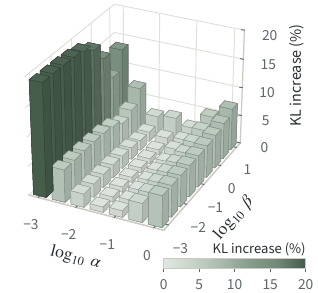}\caption{}
\end{subfigure}\hfill
\begin{subfigure}[t]{0.30\linewidth}\centering
\includegraphics[width=\linewidth]{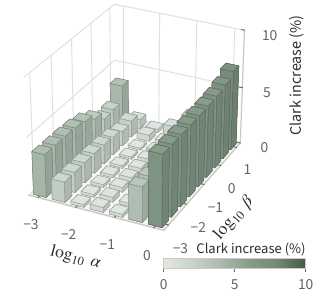}\caption{}
\end{subfigure}
\caption{Joint sensitivity to $\alpha$ and $\beta$, measured on the
inner validation grid by the median relative increase over each dataset's
grid minimum: (a) KL divergence on the nine Yeast datasets, (b) KL
divergence on the seven non-Yeast datasets, and (c) Clark distance on the
seven non-Yeast datasets. Each panel uses its own vertical axis and color
scale.}
\label{fig:parameter-sensitivity}
\end{plainfigure}
\FloatBarrier
\endgroup

%% file: tables/tab_result_main_metrics_float.tex
\begin{table}[pos=!tp]
\centering
\scriptsize
\setlength{\tabcolsep}{0pt}
\renewcommand{\arraystretch}{0.92}
\caption{Results on the seven non-Yeast datasets. Bold and underlined values mark the best and second-best distinct displayed means, respectively.}
\label{tab:result_main_metrics}
\begin{tabular*}{\textwidth}{@{\extracolsep{\fill}}l*{7}{c}@{}}
\toprule
Method & JAFFE & SBU\_3DFE & Movie & M2B & SCUT\_FBP & Twitter\_LDL & Emotion6 \\
\midrule
\multicolumn{8}{@{}l}{\textbf{(a) Cosine similarity $\uparrow$}} \\
LDL-SCL & $0.9602 \pm 0.0072$ & $0.9425 \pm 0.0022$ & $0.9331 \pm 0.0020$ & $0.7734 \pm 0.0227$ & $0.8329 \pm 0.0142$ & $0.8172 \pm 0.0087$ & $0.7258 \pm 0.0095$ \\
EDL-LRL & $0.9114 \pm 0.0100$ & $0.9445 \pm 0.0024$ & $0.9249 \pm 0.0035$ & $0.6836 \pm 0.0238$ & $0.8225 \pm 0.0156$ & $0.8222 \pm 0.0091$ & $0.7073 \pm 0.0099$ \\
LDL-LDM & $\underline{0.9608 \pm 0.0074}$ & $\underline{0.9467 \pm 0.0023}$ & $0.9369 \pm 0.0029$ & $\bm{0.7764 \pm 0.0209}$ & $\underline{0.8452 \pm 0.0150}$ & $\underline{0.8261 \pm 0.0089}$ & $\underline{0.7304 \pm 0.0095}$ \\
LDL-PLDM & $0.9124 \pm 0.0103$ & $0.9466 \pm 0.0025$ & $0.9310 \pm 0.0036$ & $0.7336 \pm 0.0215$ & $0.8402 \pm 0.0156$ & $0.8256 \pm 0.0086$ & $0.7243 \pm 0.0086$ \\
LDL-FC & $0.8915 \pm 0.0082$ & $0.9450 \pm 0.0022$ & $0.9220 \pm 0.0037$ & $0.7235 \pm 0.0233$ & $0.8169 \pm 0.0150$ & $0.8252 \pm 0.0089$ & $0.7183 \pm 0.0101$ \\
LDL-FCC & $0.8917 \pm 0.0079$ & $0.9449 \pm 0.0022$ & $0.9218 \pm 0.0034$ & $0.7235 \pm 0.0233$ & $0.8186 \pm 0.0155$ & $0.8251 \pm 0.0091$ & $0.7185 \pm 0.0104$ \\
CDL-LD & $0.8326 \pm 0.0209$ & $0.9254 \pm 0.0031$ & $0.9325 \pm 0.0021$ & $0.7645 \pm 0.0247$ & $0.8403 \pm 0.0158$ & $0.8172 \pm 0.0089$ & $0.7115 \pm 0.0094$ \\
AGLDL & $0.9540 \pm 0.0100$ & $0.9406 \pm 0.0034$ & $0.9347 \pm 0.0029$ & $0.7527 \pm 0.0178$ & $0.8382 \pm 0.0147$ & $0.7969 \pm 0.0070$ & $0.7174 \pm 0.0078$ \\
LDL-LRR & $\bm{0.9609 \pm 0.0074}$ & $0.9464 \pm 0.0023$ & $\underline{0.9370 \pm 0.0029}$ & $\bm{0.7764 \pm 0.0208}$ & $\bm{0.8453 \pm 0.0150}$ & $0.8260 \pm 0.0089$ & $\underline{0.7304 \pm 0.0095}$ \\
SA-BFGS & $0.8966 \pm 0.0107$ & $0.9459 \pm 0.0027$ & $0.9264 \pm 0.0037$ & $0.7231 \pm 0.0225$ & $0.8309 \pm 0.0178$ & $0.8253 \pm 0.0091$ & $0.7199 \pm 0.0094$ \\
\method{} & $\bm{0.9609 \pm 0.0071}$ & $\bm{0.9474 \pm 0.0023}$ & $\bm{0.9376 \pm 0.0026}$ & $\underline{0.7754 \pm 0.0203}$ & $\underline{0.8452 \pm 0.0156}$ & $\bm{0.8262 \pm 0.0088}$ & $\bm{0.7318 \pm 0.0096}$ \\
\addlinespace[1pt]\midrule
\multicolumn{8}{@{}l}{\textbf{(b) Intersection similarity $\uparrow$}} \\
LDL-SCL & $0.8865 \pm 0.0093$ & $0.8641 \pm 0.0029$ & $0.8311 \pm 0.0020$ & $0.6181 \pm 0.0193$ & $0.6682 \pm 0.0124$ & $0.6062 \pm 0.0048$ & $0.5831 \pm 0.0083$ \\
EDL-LRL & $0.8252 \pm 0.0082$ & $0.8674 \pm 0.0027$ & $0.8239 \pm 0.0041$ & $0.5877 \pm 0.0207$ & $0.6795 \pm 0.0116$ & $\bm{0.6270 \pm 0.0073}$ & $0.5857 \pm 0.0076$ \\
LDL-LDM & $\underline{0.8876 \pm 0.0099}$ & $0.8697 \pm 0.0027$ & $0.8385 \pm 0.0033$ & $\bm{0.6210 \pm 0.0183}$ & $0.6971 \pm 0.0121$ & $0.6250 \pm 0.0068$ & $\bm{0.5929 \pm 0.0089}$ \\
LDL-PLDM & $0.8263 \pm 0.0089$ & $\underline{0.8701 \pm 0.0027}$ & $0.8316 \pm 0.0046$ & $0.6159 \pm 0.0180$ & $0.6962 \pm 0.0120$ & $0.6202 \pm 0.0066$ & $\bm{0.5929 \pm 0.0077}$ \\
LDL-FC & $0.8031 \pm 0.0064$ & $0.8684 \pm 0.0024$ & $0.8205 \pm 0.0045$ & $0.6078 \pm 0.0193$ & $0.6784 \pm 0.0113$ & $0.6254 \pm 0.0074$ & $0.5907 \pm 0.0084$ \\
LDL-FCC & $0.8033 \pm 0.0059$ & $0.8682 \pm 0.0024$ & $0.8203 \pm 0.0041$ & $0.6078 \pm 0.0193$ & $0.6798 \pm 0.0112$ & $0.6257 \pm 0.0073$ & $0.5908 \pm 0.0085$ \\
CDL-LD & $0.7429 \pm 0.0147$ & $0.8443 \pm 0.0041$ & $0.8306 \pm 0.0022$ & $0.6083 \pm 0.0217$ & $0.6896 \pm 0.0134$ & $0.6136 \pm 0.0098$ & $0.5726 \pm 0.0086$ \\
AGLDL & $0.8806 \pm 0.0103$ & $0.8642 \pm 0.0041$ & $0.8363 \pm 0.0032$ & $0.6075 \pm 0.0185$ & $0.6845 \pm 0.0109$ & $0.5227 \pm 0.0032$ & $0.5840 \pm 0.0072$ \\
LDL-LRR & $\bm{0.8877 \pm 0.0099}$ & $0.8698 \pm 0.0027$ & $\underline{0.8386 \pm 0.0033}$ & $\bm{0.6210 \pm 0.0183}$ & $\underline{0.6972 \pm 0.0120}$ & $0.6249 \pm 0.0068$ & $\underline{0.5928 \pm 0.0089}$ \\
SA-BFGS & $0.8087 \pm 0.0092$ & $0.8694 \pm 0.0029$ & $0.8258 \pm 0.0045$ & $0.6084 \pm 0.0182$ & $0.6890 \pm 0.0132$ & $\underline{0.6264 \pm 0.0072}$ & $0.5915 \pm 0.0077$ \\
\method{} & $0.8873 \pm 0.0098$ & $\bm{0.8709 \pm 0.0025}$ & $\bm{0.8390 \pm 0.0029}$ & $\underline{0.6208 \pm 0.0186}$ & $\bm{0.6984 \pm 0.0129}$ & $0.6244 \pm 0.0066$ & $0.5913 \pm 0.0090$ \\
\addlinespace[1pt]\midrule
\multicolumn{8}{@{}l}{\textbf{(c) KL divergence $\downarrow$}} \\
LDL-SCL & $0.0422 \pm 0.0074$ & $0.0581 \pm 0.0022$ & $0.1026 \pm 0.0027$ & $0.4907 \pm 0.0533$ & $0.4045 \pm 0.0277$ & $0.6630 \pm 0.0156$ & $0.5707 \pm 0.0235$ \\
EDL-LRL & $0.1046 \pm 0.0120$ & $0.0579 \pm 0.0027$ & $0.1156 \pm 0.0054$ & $2.5310 \pm 0.5436$ & $0.4943 \pm 0.0862$ & $0.6525 \pm 0.0197$ & $0.6652 \pm 0.1317$ \\
LDL-LDM & $\underline{0.0414 \pm 0.0077}$ & $\underline{0.0541 \pm 0.0022}$ & $0.0957 \pm 0.0043$ & $\bm{0.4852 \pm 0.0518}$ & $\underline{0.3602 \pm 0.0267}$ & $\bm{0.6231 \pm 0.0180}$ & $\underline{0.5602 \pm 0.0188}$ \\
LDL-PLDM & $0.1025 \pm 0.0129$ & $0.0544 \pm 0.0025$ & $0.1051 \pm 0.0056$ & $0.6449 \pm 0.0709$ & $0.3792 \pm 0.0388$ & $0.6277 \pm 0.0179$ & $0.5756 \pm 0.0159$ \\
LDL-FC & $0.1359 \pm 0.0121$ & $0.0565 \pm 0.0023$ & $0.1226 \pm 0.0063$ & $0.6866 \pm 0.0751$ & $0.5050 \pm 0.0915$ & $0.6270 \pm 0.0179$ & $0.5883 \pm 0.0201$ \\
LDL-FCC & $0.1356 \pm 0.0115$ & $0.0566 \pm 0.0023$ & $0.1229 \pm 0.0056$ & $0.6866 \pm 0.0750$ & $0.4952 \pm 0.0869$ & $0.6271 \pm 0.0182$ & $0.5878 \pm 0.0199$ \\
CDL-LD & $0.2353 \pm 0.0236$ & $0.0761 \pm 0.0033$ & $0.1030 \pm 0.0028$ & $0.5105 \pm 0.0559$ & $0.3883 \pm 0.0330$ & $0.6557 \pm 0.0186$ & $0.5931 \pm 0.0243$ \\
AGLDL & $0.0496 \pm 0.0103$ & $0.0617 \pm 0.0035$ & $0.0994 \pm 0.0044$ & $0.5442 \pm 0.0523$ & $0.3765 \pm 0.0234$ & $0.7532 \pm 0.0106$ & $0.5867 \pm 0.0164$ \\
LDL-LRR & $\underline{0.0414 \pm 0.0077}$ & $0.0545 \pm 0.0024$ & $\underline{0.0956 \pm 0.0043}$ & $\bm{0.4852 \pm 0.0518}$ & $\bm{0.3601 \pm 0.0267}$ & $0.6236 \pm 0.0180$ & $0.5603 \pm 0.0188$ \\
SA-BFGS & $0.1269 \pm 0.0155$ & $0.0555 \pm 0.0029$ & $0.1131 \pm 0.0059$ & $0.6831 \pm 0.0743$ & $0.4286 \pm 0.0710$ & $0.6266 \pm 0.0188$ & $0.5851 \pm 0.0168$ \\
\method{} & $\bm{0.0413 \pm 0.0074}$ & $\bm{0.0535 \pm 0.0023}$ & $\bm{0.0948 \pm 0.0038}$ & $\underline{0.4868 \pm 0.0508}$ & $0.3611 \pm 0.0312$ & $\underline{0.6233 \pm 0.0178}$ & $\bm{0.5581 \pm 0.0213}$ \\
\addlinespace[1pt]\midrule
\multicolumn{8}{@{}l}{\textbf{(d) Canberra distance $\downarrow$}} \\
LDL-SCL & $0.6753 \pm 0.0505$ & $0.7590 \pm 0.0153$ & $1.0294 \pm 0.0115$ & $\underline{2.3025 \pm 0.0708}$ & $2.6063 \pm 0.0388$ & $6.2465 \pm 0.0244$ & $\underline{3.6982 \pm 0.0668}$ \\
EDL-LRL & $1.0597 \pm 0.0499$ & $0.7565 \pm 0.0150$ & $1.0498 \pm 0.0203$ & $3.6050 \pm 0.1645$ & $2.6233 \pm 0.0398$ & $6.2919 \pm 0.0162$ & $3.8896 \pm 0.1058$ \\
LDL-LDM & $\underline{0.6657 \pm 0.0535}$ & $0.7312 \pm 0.0137$ & $\underline{0.9775 \pm 0.0175}$ & $2.3098 \pm 0.0509$ & $\underline{2.5489 \pm 0.0439}$ & $6.2468 \pm 0.0161$ & $3.7064 \pm 0.0605$ \\
LDL-PLDM & $1.0493 \pm 0.0517$ & $\underline{0.7308 \pm 0.0147}$ & $1.0098 \pm 0.0235$ & $\bm{2.2701 \pm 0.0437}$ & $2.5680 \pm 0.0393$ & $\underline{6.2287 \pm 0.0161}$ & $3.7523 \pm 0.0601$ \\
LDL-FC & $1.2096 \pm 0.0539$ & $0.7439 \pm 0.0119$ & $1.0759 \pm 0.0236$ & $2.3358 \pm 0.0711$ & $2.6420 \pm 0.0436$ & $6.2565 \pm 0.0158$ & $3.7828 \pm 0.0609$ \\
LDL-FCC & $1.2083 \pm 0.0513$ & $0.7449 \pm 0.0119$ & $1.0772 \pm 0.0211$ & $2.3338 \pm 0.0692$ & $2.6381 \pm 0.0423$ & $6.2584 \pm 0.0158$ & $3.7811 \pm 0.0613$ \\
CDL-LD & $1.5846 \pm 0.0997$ & $0.8696 \pm 0.0215$ & $1.0256 \pm 0.0141$ & $2.3386 \pm 0.1248$ & $2.5698 \pm 0.0491$ & $6.2560 \pm 0.0210$ & $3.7284 \pm 0.0577$ \\
AGLDL & $0.7144 \pm 0.0536$ & $0.7697 \pm 0.0211$ & $0.9899 \pm 0.0180$ & $2.6084 \pm 0.0945$ & $2.5779 \pm 0.0398$ & $\bm{6.1117 \pm 0.0222}$ & $3.7222 \pm 0.0621$ \\
LDL-LRR & $\bm{0.6652 \pm 0.0535}$ & $0.7320 \pm 0.0139$ & $\bm{0.9772 \pm 0.0176}$ & $2.3095 \pm 0.0513$ & $\underline{2.5489 \pm 0.0441}$ & $6.2471 \pm 0.0162$ & $3.7065 \pm 0.0603$ \\
SA-BFGS & $1.1662 \pm 0.0648$ & $0.7381 \pm 0.0160$ & $1.0402 \pm 0.0231$ & $2.3263 \pm 0.0607$ & $2.5976 \pm 0.0465$ & $6.2599 \pm 0.0159$ & $3.7792 \pm 0.0587$ \\
\method{} & $0.6678 \pm 0.0529$ & $\bm{0.7252 \pm 0.0131}$ & $0.9781 \pm 0.0162$ & $2.3053 \pm 0.0608$ & $\bm{2.5461 \pm 0.0480}$ & $6.2440 \pm 0.0159$ & $\bm{3.6944 \pm 0.0628}$ \\
\addlinespace[1pt]\midrule
\multicolumn{8}{@{}l}{\textbf{(e) Clark distance $\downarrow$}} \\
LDL-SCL & $0.3293 \pm 0.0266$ & $0.3576 \pm 0.0065$ & $0.5423 \pm 0.0051$ & $\underline{1.2031 \pm 0.0308}$ & $1.3915 \pm 0.0156$ & $2.4003 \pm 0.0058$ & $\bm{1.6513 \pm 0.0263}$ \\
EDL-LRL & $0.5133 \pm 0.0258$ & $0.3650 \pm 0.0071$ & $0.5472 \pm 0.0091$ & $1.7836 \pm 0.0671$ & $1.3984 \pm 0.0161$ & $2.4162 \pm 0.0043$ & $1.7196 \pm 0.0423$ \\
LDL-LDM & $\underline{0.3235 \pm 0.0268}$ & $\underline{0.3471 \pm 0.0061}$ & $\underline{0.5103 \pm 0.0079}$ & $1.2066 \pm 0.0183$ & $1.3721 \pm 0.0163$ & $2.4030 \pm 0.0046$ & $1.6564 \pm 0.0239$ \\
LDL-PLDM & $0.5066 \pm 0.0222$ & $0.3484 \pm 0.0066$ & $0.5259 \pm 0.0108$ & $\bm{1.1774 \pm 0.0177}$ & $1.3790 \pm 0.0150$ & $\underline{2.3997 \pm 0.0045}$ & $1.6715 \pm 0.0231$ \\
LDL-FC & $0.5858 \pm 0.0280$ & $0.3576 \pm 0.0055$ & $0.5585 \pm 0.0112$ & $1.2147 \pm 0.0259$ & $1.4054 \pm 0.0178$ & $2.4058 \pm 0.0044$ & $1.6809 \pm 0.0234$ \\
LDL-FCC & $0.5852 \pm 0.0271$ & $0.3580 \pm 0.0057$ & $0.5591 \pm 0.0098$ & $1.2138 \pm 0.0250$ & $1.4045 \pm 0.0168$ & $2.4062 \pm 0.0045$ & $1.6804 \pm 0.0234$ \\
CDL-LD & $0.7820 \pm 0.0701$ & $0.4014 \pm 0.0090$ & $0.5366 \pm 0.0069$ & $1.2082 \pm 0.0539$ & $1.3815 \pm 0.0187$ & $2.4043 \pm 0.0063$ & $1.6590 \pm 0.0228$ \\
AGLDL & $0.3526 \pm 0.0306$ & $0.3731 \pm 0.0099$ & $0.5180 \pm 0.0083$ & $1.3177 \pm 0.0334$ & $1.3828 \pm 0.0146$ & $\bm{2.3651 \pm 0.0056}$ & $1.6600 \pm 0.0240$ \\
LDL-LRR & $\bm{0.3232 \pm 0.0268}$ & $0.3489 \pm 0.0062$ & $\bm{0.5102 \pm 0.0079}$ & $1.2066 \pm 0.0184$ & $\underline{1.3720 \pm 0.0164}$ & $2.4030 \pm 0.0046$ & $1.6565 \pm 0.0239$ \\
SA-BFGS & $0.5644 \pm 0.0301$ & $0.3542 \pm 0.0076$ & $0.5402 \pm 0.0105$ & $1.2089 \pm 0.0219$ & $1.3895 \pm 0.0169$ & $2.4065 \pm 0.0046$ & $1.6798 \pm 0.0229$ \\
\method{} & $0.3239 \pm 0.0261$ & $\bm{0.3456 \pm 0.0060}$ & $0.5118 \pm 0.0074$ & $1.2050 \pm 0.0229$ & $\bm{1.3716 \pm 0.0171}$ & $2.4025 \pm 0.0045$ & $\underline{1.6526 \pm 0.0246}$ \\
\addlinespace[1pt]\midrule
\multicolumn{8}{@{}l}{\textbf{(f) Chebyshev distance $\downarrow$}} \\
LDL-SCL & $0.0874 \pm 0.0099$ & $0.1124 \pm 0.0026$ & $0.1178 \pm 0.0013$ & $0.3742 \pm 0.0192$ & $0.2717 \pm 0.0138$ & $0.3089 \pm 0.0052$ & $0.3099 \pm 0.0107$ \\
EDL-LRL & $0.1287 \pm 0.0111$ & $\underline{0.1048 \pm 0.0025}$ & $0.1268 \pm 0.0023$ & $0.4056 \pm 0.0210$ & $0.2703 \pm 0.0112$ & $\underline{0.2957 \pm 0.0062}$ & $0.3075 \pm 0.0068$ \\
LDL-LDM & $\underline{0.0861 \pm 0.0090}$ & $0.1066 \pm 0.0025$ & $\underline{0.1135 \pm 0.0023}$ & $\bm{0.3713 \pm 0.0182}$ & $0.2506 \pm 0.0117$ & $0.2960 \pm 0.0060$ & $\bm{0.3015 \pm 0.0101}$ \\
LDL-PLDM & $0.1270 \pm 0.0081$ & $0.1056 \pm 0.0028$ & $0.1195 \pm 0.0029$ & $0.3762 \pm 0.0180$ & $0.2539 \pm 0.0118$ & $0.3002 \pm 0.0059$ & $\bm{0.3015 \pm 0.0090}$ \\
LDL-FC & $0.1453 \pm 0.0086$ & $0.1053 \pm 0.0025$ & $0.1275 \pm 0.0027$ & $0.3837 \pm 0.0195$ & $0.2713 \pm 0.0097$ & $0.2963 \pm 0.0064$ & $0.3037 \pm 0.0087$ \\
LDL-FCC & $0.1451 \pm 0.0084$ & $0.1053 \pm 0.0026$ & $0.1276 \pm 0.0025$ & $0.3837 \pm 0.0195$ & $0.2701 \pm 0.0098$ & $0.2961 \pm 0.0062$ & $0.3036 \pm 0.0086$ \\
CDL-LD & $0.1802 \pm 0.0148$ & $0.1308 \pm 0.0039$ & $0.1177 \pm 0.0016$ & $0.3839 \pm 0.0212$ & $0.2556 \pm 0.0136$ & $0.3038 \pm 0.0079$ & $0.3179 \pm 0.0115$ \\
AGLDL & $0.0911 \pm 0.0114$ & $0.1066 \pm 0.0033$ & $0.1164 \pm 0.0022$ & $0.3810 \pm 0.0181$ & $0.2620 \pm 0.0118$ & $0.3751 \pm 0.0041$ & $0.3103 \pm 0.0086$ \\
LDL-LRR & $\bm{0.0860 \pm 0.0090}$ & $0.1059 \pm 0.0029$ & $\underline{0.1135 \pm 0.0023}$ & $\bm{0.3713 \pm 0.0183}$ & $\underline{0.2504 \pm 0.0116}$ & $0.2961 \pm 0.0060$ & $\bm{0.3015 \pm 0.0101}$ \\
SA-BFGS & $0.1409 \pm 0.0109$ & $\bm{0.1047 \pm 0.0028}$ & $0.1242 \pm 0.0027$ & $0.3834 \pm 0.0184$ & $0.2613 \pm 0.0117$ & $\bm{0.2956 \pm 0.0062}$ & $\underline{0.3029 \pm 0.0083}$ \\
\method{} & $0.0870 \pm 0.0094$ & $0.1051 \pm 0.0024$ & $\bm{0.1128 \pm 0.0020}$ & $\underline{0.3715 \pm 0.0185}$ & $\bm{0.2500 \pm 0.0123}$ & $0.2966 \pm 0.0058$ & $0.3037 \pm 0.0103$ \\
\bottomrule
\end{tabular*}
\end{table}

%% file: tables/tab_result_yeast_clark_canberra.tex
\begin{table}[pos=!tp]
\centering
\caption{Clark and Canberra distances on the nine Yeast datasets, listed by suffix, with mean ranks across all nine datasets. Bold and underlined values mark the best and second-best distinct displayed means, respectively.}
\label{tab:result_yeast_clark_canberra}
\fontsize{7}{8.3}\selectfont
\medmuskip=1mu
\setlength{\tabcolsep}{0pt}
\renewcommand{\arraystretch}{1.00}
\begin{tabular*}{\textwidth}{@{\extracolsep{\fill}}l*{10}{c}@{}}
\toprule
Method & alpha & cdc & cold & diau & dtt & elu & heat & spo & spoem & Rank \\
\midrule
\multicolumn{11}{@{}l}{\textbf{(a) Clark distance $\downarrow$}} \\
LDL-SCL & $\underline{.2099 \pm .0035}$ & $.2157 \pm .0050$ & $.1396 \pm .0044$ & $.2008 \pm .0069$ & $.0982 \pm .0041$ & $.1989 \pm .0046$ & $\underline{.1826 \pm .0056}$ & $.2499 \pm .0084$ & $.1294 \pm .0087$ & $6.39$ \\
EDL-LRL & $.2101 \pm .0037$ & $.2159 \pm .0048$ & $.1395 \pm .0040$ & $.2008 \pm .0070$ & $.0983 \pm .0038$ & $.1988 \pm .0045$ & $.1828 \pm .0057$ & $.2500 \pm .0089$ & $.1292 \pm .0087$ & $7.22$ \\
LDL-LDM & $\bm{.2094 \pm .0036}$ & $\bm{.2152 \pm .0051}$ & $\underline{.1392 \pm .0042}$ & $\bm{.2005 \pm .0068}$ & $\underline{.0980 \pm .0041}$ & $\underline{.1984 \pm .0045}$ & $\bm{.1824 \pm .0056}$ & $\underline{.2496 \pm .0087}$ & $.1292 \pm .0089$ & $\underline{2.61}$ \\
LDL-PLDM & $.2101 \pm .0037$ & $.2159 \pm .0048$ & $.1394 \pm .0040$ & $\underline{.2007 \pm .0070}$ & $.0982 \pm .0039$ & $.1988 \pm .0045$ & $\underline{.1826 \pm .0057}$ & $.2498 \pm .0088$ & $\bm{.1285 \pm .0091}$ & $4.78$ \\
LDL-FC & $.2101 \pm .0037$ & $.2159 \pm .0048$ & $.1395 \pm .0040$ & $\underline{.2007 \pm .0070}$ & $.0983 \pm .0039$ & $.1988 \pm .0045$ & $.1827 \pm .0056$ & $.2499 \pm .0088$ & $\underline{.1288 \pm .0089}$ & $5.89$ \\
LDL-FCC & $.2101 \pm .0037$ & $.2159 \pm .0048$ & $.1395 \pm .0040$ & $\underline{.2007 \pm .0070}$ & $.0983 \pm .0039$ & $.1988 \pm .0045$ & $.1827 \pm .0056$ & $.2499 \pm .0089$ & $.1289 \pm .0088$ & $6.00$ \\
CDL-LD & $.2105 \pm .0036$ & $.2160 \pm .0053$ & $.1404 \pm .0043$ & $.2039 \pm .0067$ & $.0994 \pm .0044$ & $.1998 \pm .0051$ & $.1848 \pm .0058$ & $.2502 \pm .0080$ & $.1305 \pm .0093$ & $10.00$ \\
AGLDL & $.2299 \pm .0074$ & $.2470 \pm .0104$ & $.1427 \pm .0043$ & $.2110 \pm .0112$ & $.1035 \pm .0052$ & $.2153 \pm .0082$ & $.1915 \pm .0056$ & $.2586 \pm .0088$ & $.1313 \pm .0090$ & $11.00$ \\
LDL-LRR & $\bm{.2094 \pm .0036}$ & $\underline{.2154 \pm .0050}$ & $\underline{.1392 \pm .0042}$ & $\bm{.2005 \pm .0069}$ & $.0981 \pm .0041$ & $\underline{.1984 \pm .0045}$ & $\bm{.1824 \pm .0056}$ & $\underline{.2496 \pm .0087}$ & $.1292 \pm .0089$ & $2.89$ \\
SA-BFGS & $.2101 \pm .0037$ & $.2159 \pm .0048$ & $.1396 \pm .0040$ & $.2008 \pm .0070$ & $.0983 \pm .0038$ & $.1988 \pm .0045$ & $.1828 \pm .0056$ & $.2500 \pm .0089$ & $.1292 \pm .0087$ & $7.50$ \\
\method{} & $\bm{.2094 \pm .0036}$ & $\bm{.2152 \pm .0051}$ & $\bm{.1391 \pm .0041}$ & $\bm{.2005 \pm .0068}$ & $\bm{.0979 \pm .0040}$ & $\bm{.1983 \pm .0045}$ & $\bm{.1824 \pm .0054}$ & $\bm{.2492 \pm .0085}$ & $.1291 \pm .0088$ & $\bm{1.72}$ \\
\addlinespace[2pt]
\midrule
\multicolumn{11}{@{}l}{\textbf{(b) Canberra distance $\downarrow$}} \\
LDL-SCL & $.6814 \pm .0107$ & $.6467 \pm .0162$ & $.2404 \pm .0074$ & $.4309 \pm .0144$ & $.1689 \pm .0060$ & $.5829 \pm .0130$ & $.3639 \pm .0104$ & $.5137 \pm .0174$ & $.1801 \pm .0116$ & $6.28$ \\
EDL-LRL & $.6819 \pm .0115$ & $.6473 \pm .0155$ & $.2402 \pm .0068$ & $.4310 \pm .0147$ & $.1691 \pm .0055$ & $.5823 \pm .0121$ & $.3645 \pm .0109$ & $.5137 \pm .0184$ & $.1798 \pm .0116$ & $7.11$ \\
LDL-LDM & $\underline{.6793 \pm .0108}$ & $\bm{.6451 \pm .0162}$ & $\underline{.2397 \pm .0071}$ & $\bm{.4304 \pm .0143}$ & $\underline{.1686 \pm .0060}$ & $.5810 \pm .0121$ & $\underline{.3637 \pm .0106}$ & $\underline{.5131 \pm .0180}$ & $.1798 \pm .0118$ & $\underline{2.61}$ \\
LDL-PLDM & $.6819 \pm .0115$ & $.6472 \pm .0156$ & $.2400 \pm .0068$ & $.4307 \pm .0148$ & $.1689 \pm .0056$ & $.5822 \pm .0120$ & $.3641 \pm .0108$ & $.5135 \pm .0183$ & $\bm{.1789 \pm .0122}$ & $4.22$ \\
LDL-FC & $.6821 \pm .0115$ & $.6475 \pm .0155$ & $.2401 \pm .0068$ & $.4309 \pm .0147$ & $.1690 \pm .0056$ & $.5824 \pm .0120$ & $.3644 \pm .0108$ & $.5137 \pm .0183$ & $\underline{.1792 \pm .0119}$ & $6.50$ \\
LDL-FCC & $.6821 \pm .0115$ & $.6475 \pm .0155$ & $.2400 \pm .0068$ & $.4309 \pm .0147$ & $.1690 \pm .0056$ & $.5824 \pm .0120$ & $.3643 \pm .0108$ & $.5137 \pm .0183$ & $.1793 \pm .0118$ & $6.33$ \\
CDL-LD & $.6825 \pm .0107$ & $.6472 \pm .0168$ & $.2418 \pm .0073$ & $.4380 \pm .0135$ & $.1712 \pm .0066$ & $.5862 \pm .0134$ & $.3680 \pm .0110$ & $.5143 \pm .0166$ & $.1817 \pm .0124$ & $9.50$ \\
AGLDL & $.7512 \pm .0235$ & $.7529 \pm .0350$ & $.2459 \pm .0071$ & $.4518 \pm .0222$ & $.1776 \pm .0081$ & $.6322 \pm .0206$ & $.3824 \pm .0111$ & $.5312 \pm .0186$ & $.1826 \pm .0119$ & $11.00$ \\
LDL-LRR & $.6794 \pm .0107$ & $.6457 \pm .0160$ & $\underline{.2397 \pm .0071}$ & $\underline{.4305 \pm .0143}$ & $.1687 \pm .0060$ & $\underline{.5809 \pm .0121}$ & $\underline{.3637 \pm .0106}$ & $\underline{.5131 \pm .0180}$ & $.1798 \pm .0118$ & $3.11$ \\
SA-BFGS & $.6821 \pm .0115$ & $.6475 \pm .0155$ & $.2402 \pm .0068$ & $.4310 \pm .0147$ & $.1691 \pm .0055$ & $.5824 \pm .0121$ & $.3645 \pm .0108$ & $.5137 \pm .0184$ & $.1798 \pm .0116$ & $7.83$ \\
\method{} & $\bm{.6790 \pm .0107}$ & $\underline{.6452 \pm .0162}$ & $\bm{.2395 \pm .0070}$ & $\bm{.4304 \pm .0140}$ & $\bm{.1684 \pm .0059}$ & $\bm{.5807 \pm .0122}$ & $\bm{.3636 \pm .0103}$ & $\bm{.5123 \pm .0177}$ & $.1796 \pm .0117$ & $\bm{1.50}$ \\
\bottomrule
\end{tabular*}
\end{table}

%% file: tables/tab_mechanism_compact.tex
\begin{table}[pos=!htbp]
\centering\footnotesize
\setlength{\tabcolsep}{4.5pt}
\renewcommand{\arraystretch}{1.11}
\caption{Ablation results averaged across the 16 benchmark datasets under nested cross-validation. Bold marks the best score in each column.}
\label{tab:mechanism-compact}
\begin{tabular}{@{}lrrrrrr@{}}
\toprule
Variant & Chebyshev $\downarrow$ & Clark $\downarrow$ & Canberra $\downarrow$ & KL $\downarrow$ & Cosine $\uparrow$ & Intersection $\uparrow$ \\
\midrule
Shared & $0.117880$ & $0.589826$ & $1.310805$ & $0.145749$ & $0.932545$ & $0.850963$ \\
Nested & $0.117860$ & $0.589949$ & $1.311206$ & $0.145754$ & $0.932538$ & $0.850993$ \\
\method{} & $\bm{0.117708}$ & $\bm{0.589629}$ & $\bm{1.309989}$ & $\bm{0.145657}$ & $\bm{0.932577}$ & $\bm{0.851262}$ \\
\bottomrule
\end{tabular}
\end{table}

%% file: sections/6_conclusion.tex
\section{Conclusion}
\label{sec:conclusion}

This paper investigated multiscale label correlations in label distribution
learning, demonstrating that separating cross-scale structure requires
orthogonal decomposition during both manifold estimation and regularization.
Using an adaptive granular-ball hierarchy, \method{} decomposes observed
label distributions into orthogonal scale components and estimates a
dedicated reconstruction operator at each resolution. Scale-matched
regularization aligns every operator with its corresponding prediction
subspace, eliminating cross-scale interference on coarse group structure.

Under ten-fold nested cross-validation across 16 benchmarks, \method{}
achieved the best mean rank among 11 methods on all six metrics. Controlled
ablations confirmed consistent gains from both scale-specific operators and
scale matching, most notably on datasets whose granular hierarchies span
multiple levels. Inspection of the learned operators further uncovered
persistent cross-scale sign reversals across gene-expression,
facial-expression, and beauty-rating domains. More broadly, these findings
highlight a general design principle: hierarchical label structure is most
effectively exploited when the scale of regularization matches the scale of
manifold estimation. Future work will replace the shared penalty weight
$\beta$ with learned scale-adaptive weights and extend scale-matched
regularization to nonlinear predictors.